\pdfoutput=1
\documentclass{midl}

\usepackage{lmodern}
\usepackage[T1]{fontenc}
\usepackage[utf8]{inputenc}
\usepackage{microtype}
\usepackage{booktabs}
\usepackage{colortbl}
\usepackage{multirow}

\jmlrproceedings{}{}
\jmlrvolume{}
\jmlryear{2026}
\jmlrworkshop{Preprint}

\title[CT Report Generation Needs Location, Size, and Better Baselines]{No More Half Measures: CT Report Generation Needs Location, Size, and Better Baselines}

\midlauthor{\Name{Maulik Chevli\midljointauthortext{Contributed equally.}\nametag{$^{1}$}} \Email{maulikk.chevli@tum.de}\\
\Name{Johannes Brandt\midlotherjointauthor\nametag{$^{1}$}} \Email{johannes.brandt@tum.de}\\
\Name{Rickmer Braren\nametag{$^{1,4}$}}\\
\Name{Daniel Rueckert\nametag{$^{1,2,3}$}}\\
\Name{Philip M{\"u}ller\nametag{$^{1}$}}\\
\addr $^{1}$ Chair for AI in Healthcare and Medicine, Technical University of Munich (TUM) and TUM University Hospital, Munich, Germany\\
\addr $^{2}$ Dept.\ of Computing, Imperial College London, UK\\
\addr $^{3}$ Munich Center for Machine Learning (MCML), Munich, Germany\\
\addr $^{4}$ Dept.\ of Diagnostic and Interventional Radiology, UKE Hamburg, Germany}

\begin{document}
\maketitle

\begin{abstract}
A chest CT report documents the examination and guides referring clinicians in patient care, so it must be accurate not only about which abnormalities are present but also about where they lie and how large they are. Yet benchmarks for 3D CT report generation mostly score findings alone. They also rarely include reference points that show how strong a model really is. We propose an evaluation that addresses both gaps by scoring the location and size of each finding and comparing every model with a floor and a bar. A \textit{wrong-patient report}, taken from another patient, sets the floor: it shows what a report scores without reading the scan. A modular baseline built from standard components sets the bar: it shows what these components achieve without end-to-end training. Our study includes eleven open-weight models on CT-RATE ($n=1{,}564$) and ten on an external hospital cohort with German reports ($n=2{,}953$), using language-model judges and deterministic checks of anatomical location and lesion size.

When placed beside these reference points, seemingly high finding scores tell a different story. Many published models fail to clear the modular bar, about half do not even surpass the wrong-patient floor on findings across both cohorts, and clearing the floor can still rest largely on scan-independent \emph{habits}. This pattern grows more severe on finer details such as anatomical localization and lesion measurement. On CT-RATE, only three recent models, trained with larger cohorts, reinforcement learning, or dedicated measurement tools, consistently surpass the modular bar. Because published models differ widely in data and scale, we also compare modular and end-to-end models built from identical components. In this controlled setting, end-to-end training improves generalization and lung-lobe localization over the modular baseline when visual tokens are pooled inside lesion masks. 

Overall, we find that no model, published or ours, states lesion sizes reliably. High finding scores alone therefore do not show that a report is clinically useful, and new models should be judged on location and size against both the floor and the bar. We release our evaluation code and generated CT-RATE reports.
\end{abstract}


\section{Introduction}
\label{sec:introduction}

\begin{figure}[t]
\centering
\includegraphics[width=\linewidth]{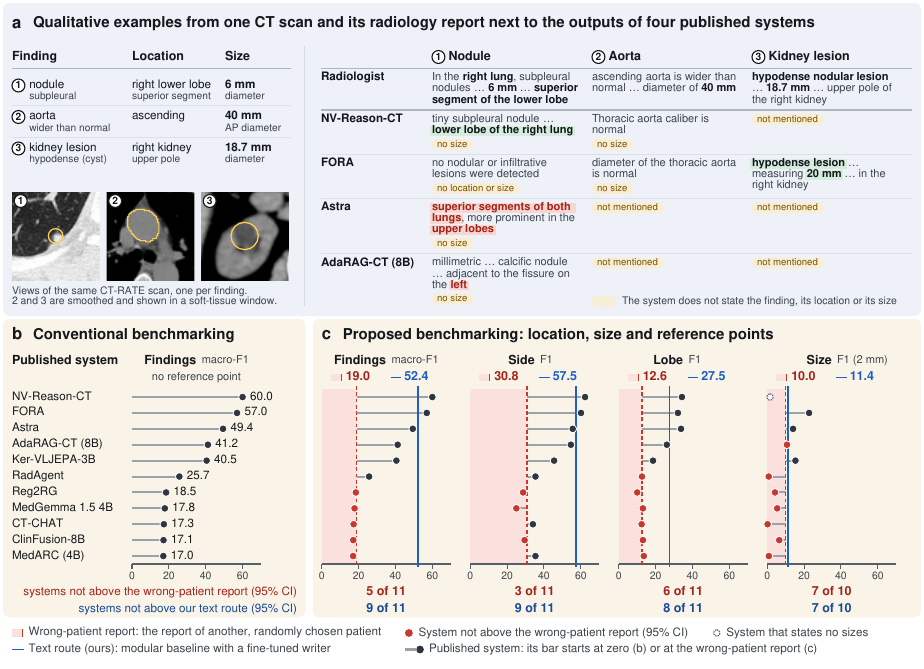}
\caption{\textbf{Published models for CT report generation often omit or misstate the location and size of findings, and many score no higher than the wrong-patient report.} \textbf{(a)}~Qualitative examples from one CT-RATE test scan. \emph{Left:} three findings that the radiologist measured, with crops of the scan. \emph{Right:} verbatim excerpts (\ldots\ marks omitted text) from the reports of the radiologist and of four published systems. Green marks agreement with the radiologist, red a mismatch (another side or lobe, alone or in addition to the correct one, or a size off by $>2$\,mm), and amber an omission. \textbf{(b)}~Conventional benchmarking: findings macro-F1 of the eleven published systems on CT-RATE, with no reference point. \textbf{(c)}~Proposed benchmarking: findings, side, lobe, and size (within 2\,mm) against two reference points, the \emph{wrong-patient report} (red) and our \emph{text route} (blue). The numbers below each panel count the systems that do not score above each reference point (95\% CI).}
\label{fig:example}
\end{figure}

Radiologists summarize a chest CT in a written report that guides patient care and serves as medical documentation \cite{bosmans2011cover}. Referring clinicians rely on this report as their primary reference, so it must not only name abnormalities but also state their locations and sizes. Management decisions for findings such as pulmonary nodules, pleural effusions, and aortic dilatation depend directly on these details. Under Lung-RADS, for example, a solid nodule measuring 6 to 8\,mm on a baseline scan requires six-month follow-up, whereas a smaller nodule requires only annual surveillance \cite{lungrads2022}. More broadly, clinicians need accurate locations and sizes to judge severity, plan procedures, and track change over time.

On standard benchmarks, 3D CT report generation appears to progress rapidly, with published systems reaching finding macro-F1 scores up to 60 on CT-RATE (Figure~\ref{fig:example}b). Yet most evaluations check only whether a model names the right finding and ignore its location and size (Figure~\ref{fig:example}a,c). Text-overlap scores and finding metrics such as macro-F1 and CRG \cite{hamamci2024ctrate,hamamci2025crg} do not verify anatomy or measurements. GREEN counts clinical errors but skips lesion sizes \cite{ostmeier2024green}, and CT-FineBench checks only details that appear in the reference report \cite{yuan2026ctfinebench}, so it does not penalize unverified measurements.

Evaluations of CT report generation also rarely include reference points that show how strong a system really is. In chest radiography, studies check that a model benefits from the image by scoring the report of another, randomly chosen patient as if it were the model's output \cite{boag2020baselines,babar2021unconditioned}. Surprisingly, published systems for 3D CT almost never report their gain over such a \textit{wrong-patient report}. In the same way, the field lacks a modular baseline assembled from existing components to show what is already achievable without end-to-end training and agentic workflows, even though simple pipelines matched complex neural models in data-to-text generation \cite{wiseman2017challenges} and chest radiography \cite{boag2020baselines,pino2021templates} in the past.

To address those gaps, we evaluate eleven published and concurrent 3D CT report generation systems on CT-RATE \cite{hamamci2024ctrate} and ten on an external hospital cohort with German reports, comparing every system against the wrong-patient report and a per-system permutation null \cite{ojala2010permutation}. Alongside standard finding metrics and the language-model judges CT-FineBench \cite{yuan2026ctfinebench} and RadMatch \cite{corbiere2026radmatch}, we introduce deterministic checks for lung-lobe localization and lesion sizing within 2\,mm (Section~\ref{sec:metrics}). We also build a missing modular baseline, called the \textit{text route}, by chaining an existing image encoder, segmentation tools, and a language model (Section~\ref{sec:methods}).

Because published systems differ widely in training data, model size, and compute, comparing them with a modular pipeline cannot isolate what end-to-end training itself adds. As an ablation study, W
we therefore train a component-matched end-to-end model, the \textit{image route}, using the same encoder, segmentation tools, and language model as the \textit{text route}, varying how visual features are passed to the language model (Section~\ref{sec:methods}).

Our evaluation shows that high finding scores alone do not translate into clinically useful reports (Figure~\ref{fig:results}). Across both cohorts, only about half of the published systems beat the wrong-patient report on findings, and among those, only three recent systems \cite{myronenko2026nvreasonct,wang2026astra,er2026fora} outperform our fine-tuned text route on placing findings in lung lobes. On lesion size, even these strongest systems leave substantial room for improvement. Explicitly accounting for where abnormalities lie and how large they are during both model design and evaluation will be essential for generated reports to serve as a dependable clinical reference in patient care.

Our work makes three contributions:

\begin{enumerate}
  \item A validation of open-weight 3D CT report generation models on a public and an external cohort, combining RadMatch, CT-FineBench, deterministic checks of location and size, the wrong-patient report, and a per-system permutation null. We release our evaluation code and generated CT-RATE reports.
  \item A component-agnostic modular baseline, the \textit{text route}, adaptable from an LLM-free template to a lightweight fine-tuned writer. It shows what existing components achieve without end-to-end training and sets a bar that end-to-end models should clear.
  \item A controlled comparison of modular and end-to-end report generation using identical components. Aggregating visual features within anatomical and lesion masks improves lobe localization over a global connector and generalizes better to the external hospital.
\end{enumerate}

\section{Datasets}
\label{sec:data}

We test every system on two chest CT cohorts: the official validation set of CT-RATE, which serves as our test set, and an external cohort from TUM University Hospital. In both, the radiologist's report is the reference standard, and our training split shares no patients with either test set.

\paragraph{CT-RATE (test set).}
Our CT-RATE test set is its official validation set \cite{hamamci2024ctrate}, with one reconstruction per study so that no examination is evaluated twice: 1,564 studies from 1,304 patients at a single hospital in Turkey. The reports are English translations of Turkish originals and state 881 sizes of nodules or masses, lymph nodes and opacities. To train our own models, we use a 95/5 patient-level split of the official training set into a training and a development set (about 22,900 and 1,200 studies, stratified by the 18 finding labels).

\paragraph{In-house cohort (external test).}
To test whether the results hold at another hospital, we use a private retrospective cohort of 2,953 chest CT examinations from 2,064 patients at TUM University Hospital in Munich, Germany. The reports are written in German and state 1,247 sizes of nodules or masses, lymph nodes and opacities. Because this cohort has no CT-RATE labels, we extract 87 abnormality labels from its reports with the RATE framework \cite{pillar0} (details in Appendix~\ref{sec:app-methods}). Compared with CT-RATE, the patients are older (median age 67 vs.\ 45 years), and the scans come from other scanners, with thinner slices and a lower dose (Appendix Table~\ref{tab:app-cohorts}). Both cohorts contain only non-contrast chest CTs. The institutional ethics committee approved the study (see Ethical Considerations).

\section{Metrics}
\label{sec:metrics}

We score all systems and both reference points identically, in four groups: text and finding scores, language-model judges, location, and size.

\paragraph{Text and finding scores.}
For comparison with prior work, we report BLEU-4 \cite{papineni2002bleu} and ROUGE-L \cite{lin2004rouge} on CT-RATE only (Appendix Table~\ref{tab:app-overlap}), since published systems write in English while our in-house references are in German. For findings, we report macro-F1 and CRG \cite{hamamci2024ctrate,hamamci2025crg} over the 18 RadBERT labels on CT-RATE and the 87 RATE labels in-house. Because the label sets differ, finding scores can be compared within a cohort but not across cohorts.

\paragraph{Language-model judges.}
We use two language-model judges: RadMatch \cite{corbiere2026radmatch} on CT-RATE, because it is validated on English reports, and CT-FineBench \cite{yuan2026ctfinebench} on both cohorts. RadMatch extracts the clinically significant findings of both reports, matches them, and marks major errors in status, side, location, size, and diagnosis. We summarize RadMatch by significant F1 (\emph{sF1}), which combines recall \emph{sRec} and precision \emph{sPrec}: \emph{sRec} is the share of significant reference findings that a report conveys without a major error, and \emph{sPrec} is the share of the report's own significant findings that the reference supports. We also show its errors per report (\emph{sER}), which favours short reports that state little. CT-FineBench checks finding presence, location, size, and severity using questions whose answers come from the reference report. Official answers exist for 1,383 CT-RATE studies, whereas in-house the judge first extracts them from the German references. Both judges run at temperature zero: RadMatch v0.3.9 uses Gemma-4-31B-it, and CT-FineBench uses Qwen3-30B-A3B \cite{yang2025qwen3}. Because RadMatch is costly, we run it on the wrong-patient report but not on the per-system null.

\paragraph{Location.}
We score location for lung and pleural findings, which map onto a fixed anatomical hierarchy. A deterministic rule-based extractor finds every positive finding in a lung context, in English and in German, and links it to the side, lobe and segment that the report states. Parenchymal findings, such as nodules, opacities and emphysema, are scored at all three levels, and pleural findings (effusion, pneumothorax and pleural thickening) at the side only. The same extractor runs on the generated and the reference report, and we compute micro-F1 over pairs of finding and location at each level.

\paragraph{Size.}
We score sizes of nodules or masses, lymph nodes and opacities as \emph{linked} sizes. Within each study and finding class, we match generated and reference sizes one to one, closest pair first. A generated size counts as correct if its matched reference size lies within 2\,mm. From these matches, we compute size precision, recall and F1. We also report \emph{Bin}: the share of reference nodule sizes whose matched generated size falls into the same size category ($<$6, 6--8, 8--15 and $\geq$15\,mm), following the Lung-RADS thresholds \cite{lungrads2022}. Location and size both come from deterministic rule-based extraction.

\section{Methods}
\label{sec:methods}

We include published 3D chest CT report generators that have public weights and inference instructions: eleven systems on CT-RATE and ten on the in-house cohort. We count a system as concurrent if it appeared within three months of our submission, which applies to NV-Reason-CT \cite{myronenko2026nvreasonct} and FORA \cite{er2026fora}. Where the authors released inference code, we ran it without any modifications. Otherwise, we followed the preprocessing and prompting steps of the paper or repository. On the in-house cohort, all models generate English reports using their released prompts rather than being prompted in German, so scan interpretation is not confounded with out-of-distribution German generation. For Reg2RG \cite{chen2025reg2rg} and AdaRAG-CT \cite{liang2026beyond}, we score the reports released by the authors on CT-RATE and run the released weights in-house, giving Reg2RG region masks mapped from VISTA3D. We run FORA twice, with its measurement modules on and off. Full FORA preprocessing details appear in Appendix~\ref{sec:app-methods}.

\subsection{Modular Baseline and Controlled Comparison}
CT report generators follow three designs: (i) pipelines that extract findings and then write text \cite{wang2023chatcad,bassi2025radgpt,dipiazza2024ctagrg,labrag2024,radalign2025,radagent2025,liang2026beyond,maye2026clargen}, (ii) end-to-end vision-language models that map visual features directly to text \cite{hamamci2024ctrate,merlin2024,chen2025reg2rg,kyung2025medregion,myronenko2026nvreasonct,wang2026astra}, and (iii) agents that let a language model call segmentation, classification, and measurement tools \cite{radagent2025,orlando2026medscribe,yu2025copilot,wang2026decoupling,liang2026rulebank,rokuss2026lesionagent}. Our text route calls the same kinds of tools in a fixed order without a planner, based on clinical workflow, so it provides a baseline that end-to-end models and agents should beat. The same design works with any encoder, segmentation toolbox, and language model. To isolate what end-to-end training adds, we build the text route and an end-to-end \textit{image route} from the same components and change how image information reaches the language model.

\paragraph{Shared components.}
CoLiPRI \cite{colipri2025} is the frozen 3D image encoder, chosen for its strong results in a benchmark of frozen encoders \cite{chevli2026bbi}. A segmentation toolbox computes masks once per scan and caches them: VISTA3D \cite{he2025vista3d} for organs and lung lobes, TotalSegmentator \cite{wasserthal2023totalsegmentator} for pleural and pericardial effusions, and a detector trained on LUNA16 \cite{setio2017luna16} for nodules. The language model is Qwen3.5-2B \cite{qwen2026qwen35,yang2025qwen3,wang2026astra,yuan2026clinfusion}.

\paragraph{Text route.}
The text route fills a structured worksheet for each scan. From the cached masks, it records nodule diameters with side and lobe, the thickness and volume of pleural effusions with side, the size of pericardial effusions, and the calibre of the aorta. A linear probe on the frozen CoLiPRI embedding then predicts each of the 18 CT-RATE findings, such as atelectasis. We train the probes and choose their thresholds on the CT-RATE development split (cross-validated macro-F1 56.0) and never refit them on test data (details in Appendix~\ref{sec:app-methods}). From this worksheet, we write reports in three ways: (i) with a deterministic template and no language model, (ii) with Qwen3.5-2B prompted with three training reports that share the scan's finding profile, and (iii) with the same model fine-tuned with LoRA.

\paragraph{Image route.}
In the image route, a connector turns the CoLiPRI patch tokens into visual tokens for Qwen3.5-2B, which we train end to end with LoRA adapters over 16 epochs (first four epochs connector-only). To test whether explicit anatomical structure improves localization, we compare three connectors on the same CT-RATE split: (i) a global Perceiver resampler (1,728 latent queries, 156\,M parameters) \cite{suprijadi2026resolution}, (ii) an anatomy-pooled connector (5.8\,M) \cite{zhu2026medarc} that aggregates patch tokens within each VISTA3D organ and lobe mask plus a volume summary, and (iii) a lesion-pooled variant (5.8\,M) that adds dedicated, dilated slots for nodule, effusion, and renal-cyst masks. Full connector architectures appear in Appendix~\ref{sec:app-methods}.

\subsection{Chance Controls}
Part of a score can be earned without looking at the scan: a report that lists the findings common in a cohort, in the cohort's usual phrasing, already matches many reference reports. We call what a system writes regardless of the scan its \emph{habits}. Two chance controls measure how much of a score \emph{habits} explain.\footnote{Code: \url{https://github.com/maulikchevli/rrg-metrics-baseline}} The \textit{wrong-patient report} scores the reference report of a randomly paired patient as if it were the prediction, which shows what the \emph{habits} of the dataset alone achieve \cite{boag2020baselines,babar2021unconditioned}. A permutation null for each system scores the system's own reports against the references of other studies, averaged over 100 shuffles, which shows what that system's \emph{habits} alone achieve \cite{ojala2010permutation}. Concurrent work applies the same null to finding F1 \cite{liu2026organic3d}. From the null $n$, the score $s$ and the maximum $m$, we compute the share of headroom above chance, $100\,(s-n)/(m-n)$, which has the form of Cohen's $\kappa$ \cite{cohen1960kappa}.

\section{Results}
\label{sec:results}

\begin{figure}[tb]
\centering
\includegraphics[width=\linewidth]{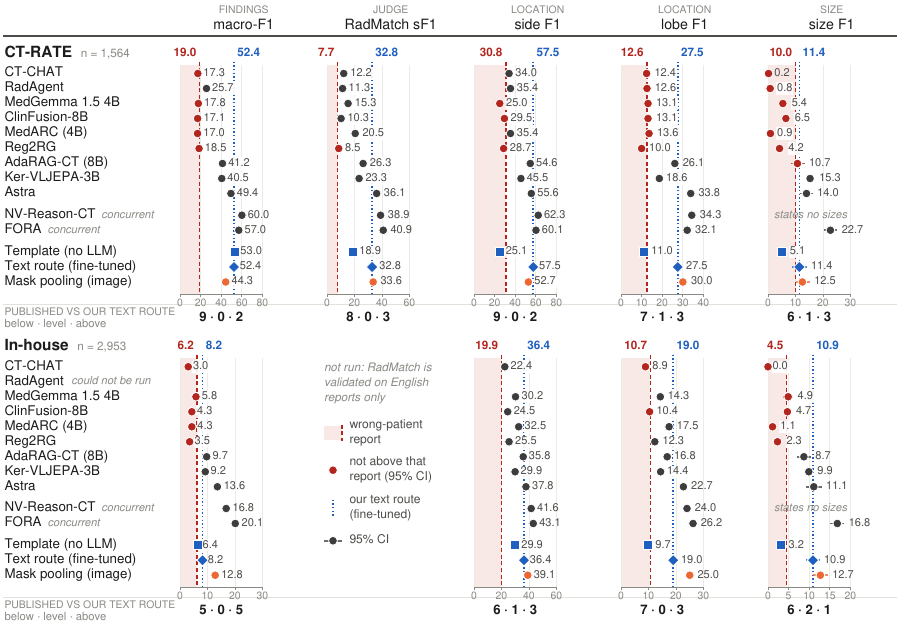}
\caption{\textbf{Most published systems do not beat our \textit{text route}, and many do not beat the wrong-patient report.} Scores with 95\% CIs (patient-level bootstrap) on CT-RATE ($n = 1{,}564$, top) and the external in-house cohort ($n = 2{,}953$, bottom); RadMatch is validated on English reports and is therefore shown for CT-RATE only. Blue: our \textit{text route} (template and fine-tuned writer); orange: our mask-pooled \textit{image route}. The three numbers under each panel count the published and concurrent systems that score below, level with, and above the fine-tuned \textit{text route} (paired 95\% CI). On CT-RATE, at most three of eleven systems score above it on any score; in-house, five of ten do so on findings, three on side and on lobe, and one on size.}
\label{fig:results}
\end{figure}

\begin{figure}[tb]
\centering
\includegraphics[width=\linewidth]{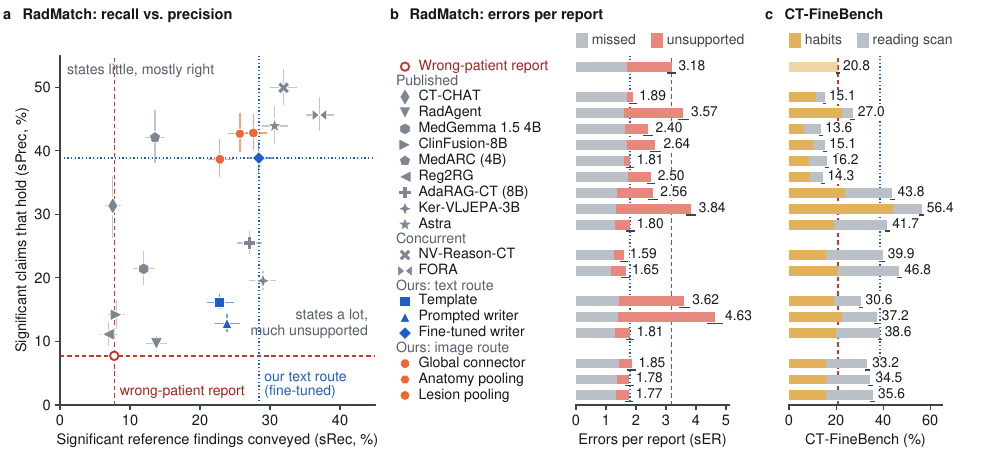}
\caption{\textbf{RadMatch penalizes unsupported findings, which CT-FineBench does not check (CT-RATE).} \textbf{(a)}~RadMatch recall (sRec) against precision (sPrec) with 95\% CIs; only Astra, NV-Reason-CT, and FORA exceed our fine-tuned \textit{text route} (blue dotted lines) on both. \textbf{(b)}~RadMatch errors per report (sER), split into missed or contradicted (sFN) and unsupported or contradicting (sFP) findings. A low sER can result from stating little: CT-CHAT and MedARC have an sER close to Astra's but convey less than half as many significant findings. \textbf{(c)}~CT-FineBench score, split into \emph{habits} (a system's reports scored against other patients' questions) and the gain from reading the scan. Ker-VLJEPA-3B scores highest here (56.4, of which 44.2 from \emph{habits}) but has the highest sER among published systems (3.84). All values: Appendix Tables~\ref{tab:app-radmatch} and~\ref{tab:app-radmatch-attr}.}
\label{fig:judges}
\end{figure}

Figure~\ref{fig:results} compares all published systems against the wrong-patient report and our text route on both cohorts, and Figure~\ref{fig:judges} compares RadMatch and CT-FineBench on CT-RATE.

\paragraph{Many systems do not beat another patient's report, and few beat our text route.}
The wrong-patient report uses no information from the scan, yet five of the eleven published systems do not exceed its macro-F1 on CT-RATE (Figure~\ref{fig:results}). On the in-house cohort, the same five systems fall below it on macro-F1 and CRG, and every system that clears the wrong-patient report on CT-RATE also clears it in-house (Figure~\ref{fig:results}, Table~\ref{tab:results-ih}). Both language-model judges confirm this shortfall on CT-RATE: CT-FineBench produces the same exact pattern, and on RadMatch three of those five systems convey about as many clinically significant findings as the wrong-patient report (CT-CHAT 7.5, ClinFusion-8B 8.0, Reg2RG 6.9 vs.\ 7.8; Appendix Table~\ref{tab:app-radmatch}).

The share of systems at or below chance grows on location and size. Six of eleven systems place findings in lung lobes no better than the wrong-patient report, and CT-FineBench's location questions rank the same six systems lowest (Appendix Table~\ref{tab:app-ctfb-ct-1}). Lesion sizing is weaker still: requiring a stated size to match the right finding within 2\,mm leaves seven of the ten systems that state sizes at or below the wrong-patient report (10.0 F1), while NV-Reason-CT uses only descriptive adjectives (tiny, small, big) rather than numbers. Even the highest-scoring system on size, FORA, reaches only 22.7 size F1 on CT-RATE and 16.8 in-house (Appendix Tables~\ref{tab:main}, \ref{tab:results-ih}, \ref{tab:app-sizes-ct}, and~\ref{tab:app-sizes-ih}). These counts change by at most two systems when a language model (Gemma-4-31B-it) re-extracts location and size from every report (Spearman $\rho\geq0.95$ on both cohorts, Appendix Table~\ref{tab:app-extractor}). On German reports, the rule-based extractor finds about six in ten of the side mentions that the language model finds, so in-house location scores are conservative and in-house segment scores are unreliable.

Comparing published systems against our modular baseline sets an equally strict bar on CT-RATE (Figure~\ref{fig:results}). Even our fixed template, without a language model or any training, reaches 53.0 macro-F1, surpassed among published systems only by NV-Reason-CT and FORA. Yet this template names lobes no better than the wrong-patient report because its probes predict whether a finding is present rather than where it lies. After 1.4 GPU-hours of LoRA fine-tuning, at most three of the eleven published systems beat our text-route writer on any CT-RATE score. Only NV-Reason-CT and FORA score higher on findings and side, only these two and Astra score higher on lobes and RadMatch sF1 (36.1--40.9 vs.\ 32.8, Figure~\ref{fig:judges}a), and only FORA (22.7), Ker-VLJEPA-3B (15.3), and Astra (14.0) score strictly higher on size (AdaRAG-CT at 10.7 is statistically level with the writer's 11.4). Even FORA, the strongest published system on RadMatch, misses nearly two thirds of clinically significant findings or reports them with a major error (sRec 37.1\%, sER 1.65).

\begin{figure}[tb]
\centering
\includegraphics[width=\linewidth]{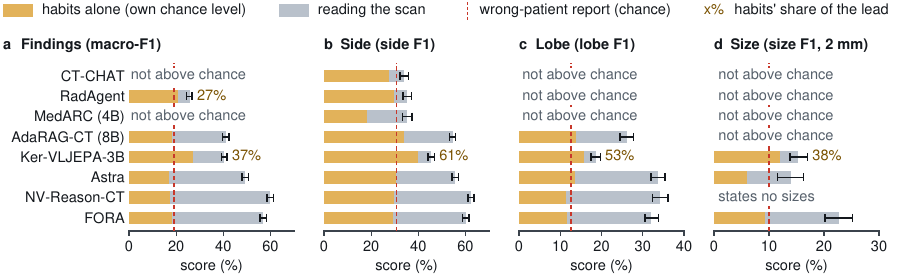}
\caption{\textbf{Beating the wrong-patient report can rest largely on a system's \emph{habits}.} CT-RATE scores on \textbf{(a)}~findings, \textbf{(b)}~side, \textbf{(c)}~lobe, and \textbf{(d)}~size (within 2\,mm) for published and concurrent systems whose 95\% CI lies above the wrong-patient report (red dashed line), with other cells marked ``not above chance''. MedGemma 1.5 4B, ClinFusion-8B, and Reg2RG are not above the wrong-patient report on any of the four scores and are not shown. Each bar shows a score with its 95\% CI (patient-level bootstrap), split into the system's own permutation null (amber: its reports scored against other patients' references, mean of 100 shuffles) and the gain from reading the scan (grey). Where \emph{habits} account for at least 25\% of the lead over the wrong-patient report, the share is printed. Every system shown scores above its own permutation null (paired 95\% CI).}
\label{fig:chance}
\end{figure}

\paragraph{Beating the wrong-patient report can rest on scan-independent \emph{habits}.}
Clearing the wrong-patient report does not by itself show that a system uses the scan information (Figure~\ref{fig:chance}). For Ker-VLJEPA-3B, scan-independent \emph{habits} account for 37 to 61\% of its lead over the wrong-patient report, compared with at most 13\% for NV-Reason-CT, FORA, Astra, and AdaRAG-CT. Those same \emph{habits} explain why the two language-model judges disagree (Figure~\ref{fig:judges}, Appendix Tables~\ref{tab:app-radmatch} and~\ref{tab:app-radmatch-attr}). Ker-VLJEPA-3B ranks highest on CT-FineBench (56.4, of which 44.2 comes from \emph{habits}) because CT-FineBench checks only statements present in the reference report. RadMatch, by contrast, penalizes its 2.52 unsupported findings per report and assigns it the highest error rate among published systems (sER 3.84, sF1 23.3). Conversely, short reports such as CT-CHAT achieve a low sER (1.89) by stating little while missing most significant findings (Figure~\ref{fig:judges}a,b).

\begin{figure}[tb]
\centering
\includegraphics[width=\linewidth]{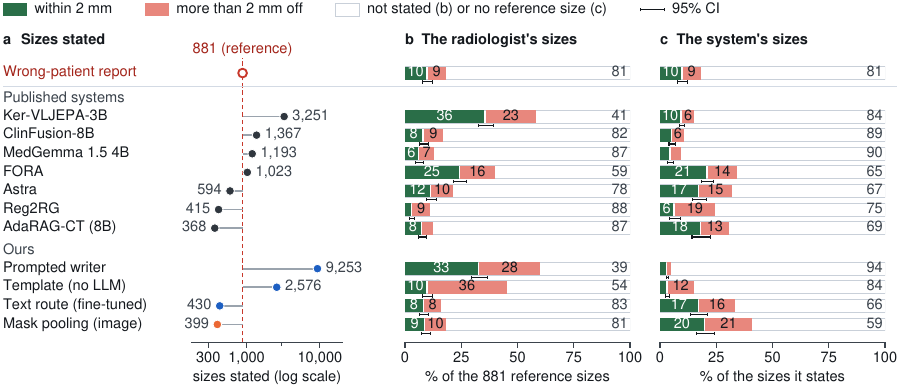}
\caption{\textbf{A system's size score depends mostly on how many sizes it states (CT-RATE).} \textbf{(a)}~Total sizes stated (log scale) vs.\ the 881 reference sizes (red dashed line; dark: published/concurrent; blue: \textit{text route}; orange: \textit{image route}). \textbf{(b)}~Breakdown of the 881 reference sizes into those matched within 2\,mm (green; recall), off by $>2$\,mm (red), or omitted (white). \textbf{(c)}~Breakdown of stated sizes into those within 2\,mm of a reference size (green; precision), off by $>2$\,mm (red), or lacking a reference counterpart (white). Whiskers under green bars show 95\% patient-level bootstrap CIs. When both a system and the radiologist state a size for a finding, they agree within 2\,mm in 47--61\% of cases (vs.\ 53\% for the wrong-patient report, 22\% for our template, and 26\% for Reg2RG). Systems stating fewer than 100 sizes (CT-CHAT, RadAgent, MedARC, NV-Reason-CT) are omitted.}
\label{fig:sizes}
\end{figure}

\paragraph{Size scores depend on how many sizes a system states, and judges miss measurement loss.}
Across all systems on CT-RATE, linked-size F1 depends mostly on how many sizes a system states (Figure~\ref{fig:sizes}). Even when a system and the radiologist both measure the same finding, they agree within 2\,mm in 47 to 61\% of cases, compared with 53\% for the wrong-patient report. Our text-route variants illustrate this volume effect under identical inputs. The fixed template prints every measurement from the segmentation toolbox, most of which have no counterpart in the reference report. This volume bias pull its size F1 down to half the wrong-patient report (5.1 vs.\ 10.0). Prompting Qwen3.5-2B on the same worksheet improves side and lobe localization, but the untrained model floods the report with 9,253 stated sizes (against 881 in the references) and stays below chance on size F1 (5.7). Fine-tuning the writer makes it selective, cutting stated sizes to 430 and lifting size F1 to 11.4.

Neither clinical language-model judges nor standard text metrics detect when a real system loses its measurement ability. When we switch off FORA's measurement modules, its macro-F1, lobe F1, CT-FineBench, and RadMatch scores barely move (RadMatch sF1 40.9 vs.\ 41.6, wrong-size share 32.2\% vs.\ 32.4\%, Appendix Tables~\ref{tab:app-radmatch} and~\ref{tab:app-radmatch-attr}). Only linked-size F1 registers the switch, dropping from 22.7 to 17.8 on CT-RATE and from 16.8 to 13.5 in-house (paired bootstrap, $p<0.01$ on both cohorts). Standard text and finding metrics are similarly blind: flipping a finding's side, moving it to another lobe, or shifting its size by 5\,mm leaves finding scores unchanged and lowers BLEU-4, ROUGE-L, and F1-RadGraph by at most 3.4 points (Appendix Table~\ref{tab:app-injected}).

\begin{figure}[tb]
\centering
\includegraphics[width=\linewidth]{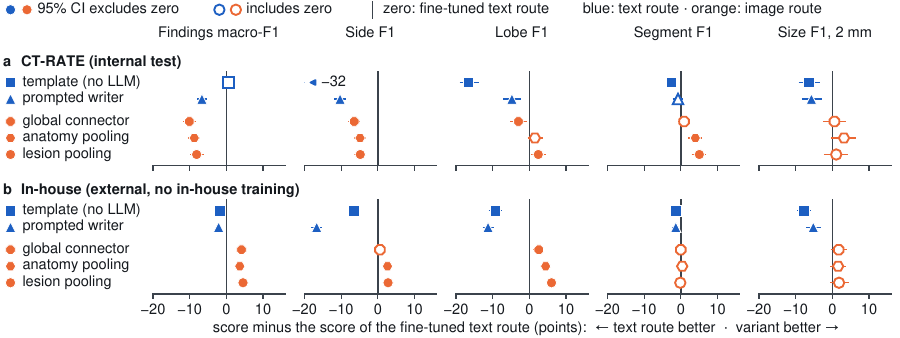}
\caption{\textbf{With identical components, the \textit{text route} scores higher on findings and side on CT-RATE, and the \textit{image route} scores higher on findings and lobes on the external cohort.} Each symbol shows a variant's score minus that of our fine-tuned \textit{text route} (vertical line at zero) with its paired 95\% CI (patient-level bootstrap), on \textbf{(a)}~CT-RATE and \textbf{(b)}~the external in-house cohort, where models run as trained on CT-RATE. All variants share CoLiPRI, the segmentation toolbox, and Qwen3.5-2B. On CT-RATE lobes, only the lesion-pooled connector scores higher than the \textit{text route}. On size, no variant scores higher in either cohort: the template and the prompted writer score lower, and the \textit{image route} connectors do not differ from it. Arrows mark values beyond the axis.}
\label{fig:matched}
\end{figure}

\paragraph{End-to-end training improves location and transfer, at 35 times the GPU-hours.}
To isolate what end-to-end training adds, we keep the frozen CoLiPRI encoder, cached segmentation masks, and base Qwen3.5-2B model fixed, and vary how scan information reaches the decoder (Figure~\ref{fig:matched}, Appendix Tables~\ref{tab:main}, \ref{tab:results-ih}, and~\ref{tab:app-paired}). Within the image route on CT-RATE, pooling visual tokens inside anatomical and lesion masks raises lobe F1 from 24.6 to 30.0 over the global Perceiver connector while using far fewer parameters (5.8\,M vs.\ 156\,M). On RadMatch, lesion pooling likewise raises sF1 from 28.7 to 33.6 (comparable to the trained writer at 32.8) and reduces wrong-side errors from 14.0\% to 8.8\% (Figure~\ref{fig:judges}, Appendix Tables~\ref{tab:app-radmatch} and~\ref{tab:app-radmatch-attr}). Comparing both routes directly on CT-RATE, the fine-tuned text writer leads on findings and side, only the lesion-pooled connector scores higher on lobes (Figure~\ref{fig:matched}a), and both routes tie on size under the rule-based extractor (Appendix Table~\ref{tab:app-extractor}).

On the in-house cohort without local fine-tuning, the advantage flips (Figure~\ref{fig:matched}b, Table~\ref{tab:results-ih}). The 18 CT-RATE probes do not transfer well. The template scores near the wrong-patient report on findings (6.4 vs.\ 6.2 macro-F1), and the trained writer trails five published systems on findings and three on side and lobes. The trained writer stays above the wrong-patient report on size F1, but 680 of its 749 stated lymph-node sizes repeat a stock CT-RATE phrase, and its nodule size categories are no better than the wrong-patient report. By contrast, all three image-route connectors beat the trained writer on findings and lobes, and the lesion-pooled connector trails only FORA on lobes and size. The image route likely transfers better because it reads visual tokens directly rather than passing through 18 fixed CT-RATE probes under the hospital's 87-label schema.

This generalization comes at a steep training cost. The text-route writer trains in 1.4 GPU-hours, whereas the end-to-end image route requires roughly 35 times more GPU-hours (47.6--49.7) and still does not reach the writer's macro-F1 on CT-RATE.

\section{Discussion and Conclusion}
\label{sec:discussion}

Our validation shows that standard finding benchmarks overstate how clinically useful 3D CT report generators are. On CT-RATE, a fixed template without any language model scores higher than nine of eleven published systems on findings, yet it names lobes no better than a report written for another patient. Improving finding scores alone does not guarantee that a report locates or measures abnormalities accurately, and the same location and size gaps among published systems persist on our external hospital cohort. At the same time, the template's drop to near-chance findings on the 87-label hospital cohort (6.4 vs.\ 6.2 for the wrong-patient report) shows a key limit of fixed-label probes when clinical vocabularies shift across sites. To make evaluations clinically informative, researchers should score anatomical location and lesion size alongside findings, validate externally, and report both a wrong-patient baseline and a permutation null for each system.

Accurate lesion measurement remains an open challenge. None of the systems that we evaluated states sizes reliably, and evaluating sizes against free-text reports is itself difficult. A model can inflate recall simply by listing many sizes, whereas precision is penalized when a model reports a real finding that the radiologist chose not to measure \cite{dhingra2019parent}. Measuring progress reliably will require reference standards built explicitly for sizing, or retrospective audits that verify generated measurements directly against volumetric segmentations.

This gap is especially urgent as tool-using agents begin to insert measured values into reports \cite{liang2026rulebank}. Current agent papers evaluate reports with text overlap, finding labels, GREEN, or CT-FineBench, and none compares against a report written for another patient \cite{orlando2026medscribe,yu2025copilot,liang2026rulebank}. Among those scores, only CT-FineBench checks size, and it ignores any value that is missing from the reference report. That blind spot explains why Ker-VLJEPA-3B achieves the highest CT-FineBench size score (46.5; Table~\ref{tab:app-ctfb-ct-1}), even though its stated sizes have no higher precision than another patient's report (9.7 vs.\ 10.0) and RadMatch assigns it the most unsupported findings among published systems. Likewise, because switching off FORA's measurement modules goes undetected by both CT-FineBench and RadMatch, even CT-validated clinical-significance judges may not replace dedicated precision-aware size metrics. As models place more numerical measurements into clinical text, the precision of those numbers requires its own dedicated score.

Our controlled comparison also hints what explicit anatomical guidance adds to end-to-end training. Training on image-report pairs alone teaches a model the coarse side of a finding, but naming finer lobes and segments requires explicit spatial structure. In our image route, pooling visual tokens inside anatomical and lesion masks raises lobe F1 from 24.6 to 30.0 over a global connector on CT-RATE and transfers cleanly across sites and label vocabularies to the external hospital (Tables~\ref{tab:main} and~\ref{tab:results-ih}). Despite these gains, masks remain underused by existing systems that already include segmentation tools, such as Reg2RG and RadAgent. The concurrent FORA is the notable exception, as it routes findings through organ masks and measures lesions with dedicated tools.

On CT-RATE, only NV-Reason-CT, Astra, and FORA score higher than our fine-tuned \emph{text route} baseline on two or more of findings, side, lobe, and size. Their designs reflect larger training cohorts (such as roughly 305,000 examinations for FORA \cite{er2026fora}), reinforcement learning in NV-Reason-CT and Astra \cite{myronenko2026nvreasonct,wang2026astra}, and dedicated measurement modules. Yet major gaps remain. NV-Reason-CT and Astra locate lung lobes well, but they require industry-scale compute, and neither reports lesion sizes reliably. Neither system's reinforcement-learning reward checks stated sizes: NV-Reason-CT rewards matching abnormalities, and Astra rewards matching keywords in each anatomical region. Rewards that also check location and size, ideally against segmentations rather than free-text reports alone, are a natural target for future training.

In conclusion, high finding scores on a single benchmark do not show that a 3D CT report generator is clinically useful. As stated earlier, to track real progress, evaluations should score anatomical location and lesion size alongside findings, validate on external hospital cohorts, and compare every system with two reference points: the wrong-patient report, to show what a report scores without reading the scan, and a modular baseline assembled from standard components. Because any group can build this text route inexpensively from its own image encoder, segmentation tools, and language model, and trace its template outputs directly to specific probes or masks, it sets a practical bar that shows what end-to-end training and agentic workflows truly add.

\section*{Limitations}
\label{sec:limits}

Every metric compares generated text against a radiologist's report. Because radiologists might not document every minor or incidental finding, recall reflects only what was reported, and precision becomes a lower bound. Overcoming this ceiling will require validation datasets with comprehensive image-level annotations paired with structured reports that document all present findings. All scores come from automatic extraction of report text, as in published work that reports finding F1 (for example, the 18 RadBERT labels on CT-RATE), so extraction errors add noise to every score. Both CT-FineBench and RadMatch rely on language-model judges that can carry grading biases. RadMatch ran only on English CT-RATE reports, without study indications or a per-system permutation null.

Cross-system rankings also reflect differences in training data and model scale. On the single-site external cohort, all evaluated models generated English reports scored against German references. Cross-lingual mismatches may therefore affect scores, and we did not test generating or translating reports directly into German, as local clinical deployment would require. Moreover, the worksheet measures nodules, effusions, and the aorta, whereas linked size also covers lymph nodes and opacities, and coarse patch resolution limits measurement precision in the image route. Finally, all scores are automatic proxies and testing clinical impact requires a prospective reader study.

\clearpage
\midlacknowledgments{The authors express their gratitude to the members of the IDERHA consortium (\url{https://www.iderha.org/}). This project received support from the Innovative Health Initiative Joint Undertaking (IHI JU) under grant agreement No.\ 101112135, supported by the European Union’s Horizon Europe research and innovation programme alongside COCIR, EFPIA, EuropaBio, MedTech Europe, and Vaccines Europe, with co-funding provided by the European Union, the private members, and contributing partners of the IHI JU. The views, findings, and opinions expressed herein are solely those of the authors and do not necessarily reflect the official policies or positions of the aforementioned entities, none of which can be held liable or responsible for them.}

\section*{Ethical Considerations}
\label{sec:ethics}

\paragraph{Compliance with Ethical Standards.}
All procedures complied with the Declaration of Helsinki. Retrospective analysis of the in-house cohort was approved by the Ethics Committee of the Technical University of Munich (87/18S) with a waiver of informed consent; CT-RATE was used under its original approval (Istanbul Medipol University Clinical Research Ethics Committee, E-10840098-772.02-6841). All data were anonymized and processed under applicable data protection law.

\paragraph{Clinical Intended Use and Risks.}
All models and pipelines in this study are research prototypes designed to evaluate report accuracy and measurement fidelity. They are not cleared medical devices and must not be used for clinical triage or autonomous reporting without oversight from a board-certified radiologist, as hallucinated measurements or omitted findings could cause patient harm.

\paragraph{Code, Data, and AI Assistance.}
Evaluation code, scripts, and our generated CT-RATE reports are released under Apache-2.0 (reports under the CT-RATE license; \url{https://github.com/maulikchevli/rrg-metrics-baseline}); third-party weights are not redistributed. CT-RATE is available from its providers, and while the private in-house cohort cannot be shared, all processing code is included.
During the preparation of this work, the authors used Anthropic's Claude and Google Gemini for English grammar, structural checks, and minor rephrasing. The authors also used both models for code revision and debugging. After using these tools, the authors reviewed and edited the content as needed and take full responsibility for the content of the published article. 

\bibliography{references}

\appendix

\section{Additional Method Details}
\label{sec:app-methods}

\paragraph{Cohorts.}
Table~\ref{tab:app-cohorts} compares the two cohorts, computed from the DICOM metadata of each study (one reconstruction per CT-RATE study). The in-house examinations were requested by inpatient wards, the emergency department, and outpatient clinics.
\begin{table}[t]
\centering
\scriptsize
\setlength{\tabcolsep}{3pt}
\caption{\textbf{Cohort characteristics.} One reconstruction per CT-RATE study. Age at each patient's first study.
CT-RATE metadata record no tube voltage and give slice spacing instead of slice thickness; the CT-RATE paper gives May 2015 to January 2023 as the acquisition window of the whole dataset, and its reports were translated from Turkish with Google Translate and corrected by bilingual medical students \cite{hamamci2024ctrate}. Our CT-RATE training and
development splits are drawn from the official training set.}
\label{tab:app-cohorts}
\resizebox{\linewidth}{!}{%
\begin{tabular}{@{}lccc@{}}
\toprule
 & \multicolumn{2}{c}{CT-RATE} & In-house \\
\cmidrule(lr){2-3}\cmidrule(l){4-4}
 & Test (validation set) & Training set & Test (external) \\
\midrule
Hospital & \multicolumn{2}{c}{Istanbul Medipol University Mega Hospital} & TUM University Hospital, Munich \\
Studies (patients) & 1,564 (1,304) & 24,128 (20,000) & 2,953 (2,064) \\
Acquisition period & 2016--2022 & 2016--2022 & 2004--2024 \\
\quad studies from 2020 onwards & 88.7\% & 88.2\% & 94.2\% \\
Age, median (IQR), years & 45 (34--60) & 45 (34--61) & 67 (55--77) \\
Women, \% of patients & 44.3 & 42.4 & 39.6 \\
Contrast & \multicolumn{2}{c}{none} & none \\
Vendors, \% of studies & \begin{tabular}[t]{@{}c@{}}Philips 60.9, Siemens 31.0,\\Philips--Neusoft 8.0\end{tabular} & \begin{tabular}[t]{@{}c@{}}Philips 58.9, Siemens 33.0,\\Philips--Neusoft 8.0\end{tabular} & \begin{tabular}[t]{@{}c@{}}Philips 86.2,\\Siemens 13.8\end{tabular} \\
Scanner models (most common) & 5 (iCT 256, 50\%) & 7 (iCT 256, 49\%) & 10 (IQon Spectral, 60\%) \\
Tube voltage & -- & -- & 120 kVp \\
Slice thickness or spacing, median & 1.5 mm & 1.5 mm & 0.9 mm \\
In-plane pixel spacing, median & 0.45 mm & 0.46 mm & 0.76 mm \\
CTDIvol, median (IQR), mGy & 7.3 (4.6--10.1) & 7.5 (4.6--10.3) & 3.4 (2.2--5.3) \\
Report language & \multicolumn{2}{c}{English (machine-translated from Turkish, reviewed)} & German \\
Reference labels & \multicolumn{2}{c}{18 (CT-RATE)} & 87 (extracted with RATE) \\
Reference sizes stated & 881 & -- & 1,247 \\
\bottomrule
\end{tabular}}
\end{table}

\paragraph{German reports.}
The in-house reference reports are scored in German, without translation, and only open-weight language models that run on our own servers read them. For the finding labels, the RATE framework \cite{pillar0} poses 87 yes/no questions about each report to a language model, Qwen3-30B-A3B \cite{yang2025qwen3}, which is RATE's default. We use the same model and questions for the German reference reports and for the generated reports, which are in English. Locations and sizes come from the rule-based extractor, which has German rules (Section~\ref{sec:metrics}).

\paragraph{FORA preprocessing.}
FORA \cite{er2026fora} keeps its own organ segmentation and, as in its paper, receives all reconstructions of a CT-RATE study. Because the public CT-RATE volumes store no display windows, we supply a soft-tissue window and a lung window.

\paragraph{Image-route connectors.}
Within each VISTA3D anatomy mask, the anatomy-pooled connector \cite{zhu2026medarc} (5.8\,M parameters) keeps the most atypical patch tokens, merges the remaining tokens into a few context tokens, and appends a digest of the whole volume. The lesion-pooled variant (5.8\,M) adds dedicated slots for nodule, effusion, and renal-cyst masks, dilates those masks by one patch with a larger token budget so small focal lesions are not obscured by surrounding anatomy, and scales each organ's token budget with its mask size.

\paragraph{Text-route probe protocol.}
The 18 probes are L2-regularized logistic regressions ($C=1$, balanced class weights, seed 42). We fit them on the CT-RATE development split (1,212 scans from 998 patients) and choose each threshold on 5-fold patient-grouped out-of-fold predictions (macro-F1 56.0). On the CT-RATE test set, the same probes reach 54.2, which we report for reference only. The in-house embeddings are computed in a different scan orientation, so for the in-house cohort we fit the probes on the same development scans in that orientation (out-of-fold macro-F1 56.3) and apply them to all 2,953 in-house scans.

\section{Confidence intervals and full tables}
\label{sec:ci}
We report 95\% confidence intervals for every row of Tables~\ref{tab:main} and~\ref{tab:results-ih} from a patient-level bootstrap (B$=$1{,}000), which resamples patients together with all their studies.

\definecolor{cigrey}{gray}{0.3}
\providecommand{\cival}[3]{{\renewcommand\arraystretch{0.5}\begin{tabular}[t]{@{}c@{}}#1\\{\tiny\color{cigrey}[#2,\,#3]}\rule[-3pt]{0pt}{0pt}\end{tabular}}}
\providecommand{\nochance}{\rlap{\textsuperscript{\dag}}}
\providecommand{\hd}[1]{\begin{tabular}[b]{@{}c@{}}#1\end{tabular}}
\providecommand{\nm}[1]{\begin{tabular}[t]{@{}l@{}}#1\end{tabular}}
\providecommand{\gain}[2]{#1\,{\tiny(#2)}}
\providecommand{\gainnc}[2]{#1\textsuperscript{\dag}\,{\tiny(#2)}}
\definecolor{ctrlrow}{gray}{0.9}
\begin{table*}[t]
\centering
\scriptsize
\setlength{\tabcolsep}{3.6pt}
\setlength{\aboverulesep}{0.2ex}
\setlength{\belowrulesep}{0.3ex}
\setlength{\abovecaptionskip}{3pt}
\resizebox{\textwidth}{!}{\begin{tabular}{@{}lcccccccccc@{}}
\toprule
 & \multicolumn{2}{c}{Labels} &  & \multicolumn{3}{c}{Location F1} & \multicolumn{4}{c}{Size linked to the finding} \\
\cmidrule(lr){2-3}\cmidrule(lr){5-7}\cmidrule(l){8-11}
System & \multicolumn{1}{c}{Macro-F1} & \multicolumn{1}{c}{CRG} & \multicolumn{1}{c}{CTFB} & \multicolumn{1}{c}{Side} & \multicolumn{1}{c}{Lobe} & \multicolumn{1}{c}{Seg.} & \multicolumn{1}{c}{P} & \multicolumn{1}{c}{R} & \multicolumn{1}{c}{F1} & \multicolumn{1}{c}{Bin} \\
\midrule
\rowcolor{ctrlrow}\nm{Report of\\another patient} & \cival{19.0}{17.7}{20.1} & \cival{35.0}{34.7}{35.3} & \cival{20.8}{19.8}{21.8} & \cival{30.8}{29.3}{32.3} & \cival{12.6}{11.3}{14.0} & \cival{1.9}{1.3}{2.7} & \cival{10.0}{7.9}{12.3} & \cival{10.0}{7.8}{12.2} & \cival{10.0}{7.9}{12.1} & \cival{10.8}{8.1}{13.6} \\
\midrule
\multicolumn{11}{@{}l}{\textbf{Published systems}} \\
CT-CHAT & \cival{\gain{17.3}{7.4}}{16.1}{18.4} & \cival{\gain{36.8}{3.2}}{36.5}{37.1} & \cival{\gain{15.1}{3.9}}{14.3}{15.8} & \cival{\gain{34.0}{8.6}}{32.3}{35.8} & \cival{\gain{12.4}{3.6}}{10.8}{14.1} & \cival{\gainnc{1.9}{0.4}}{1.1}{2.8} & \cival{\gainnc{33.3}{21.6}}{0.0}{100.0} & \cival{\gainnc{0.1}{0.1}}{0.0}{0.4} & \cival{\gainnc{0.2}{0.1}}{0.0}{0.7} & \cival{\gainnc{0.0}{\ensuremath{-}0.1}}{0.0}{0.0} \\
RadAgent & \cival{\gain{25.7}{6.1}}{24.4}{26.8} & \cival{\gain{36.6}{3.3}}{36.2}{37.1} & \cival{\gain{27.0}{5.6}}{25.9}{28.1} & \cival{\gain{35.4}{8.1}}{33.6}{37.2} & \cival{\gain{12.6}{3.1}}{11.0}{14.2} & \cival{\gainnc{2.3}{0.6}}{1.4}{3.3} & \cival{\gainnc{4.1}{\ensuremath{-}4.2}}{0.9}{8.4} & \cival{\gainnc{0.5}{\ensuremath{-}0.4}}{0.1}{1.0} & \cival{\gainnc{0.8}{\ensuremath{-}0.8}}{0.2}{1.7} & \cival{\gainnc{0.4}{\ensuremath{-}0.8}}{0.0}{0.9} \\
MedGemma 1.5 4B & \cival{\gain{17.8}{11.5}}{16.5}{19.1} & \cival{\gain{35.8}{3.2}}{35.5}{36.0} & \cival{\gain{13.6}{7.9}}{12.9}{14.3} & \cival{\gain{25.0}{12.5}}{23.3}{26.8} & \cival{\gain{13.1}{6.6}}{11.5}{14.8} & \cival{\gainnc{0.0}{0.0}}{0.0}{0.0} & \cival{\gain{4.7}{1.5}}{3.4}{6.1} & \cival{\gain{6.4}{2.0}}{4.6}{8.3} & \cival{\gain{5.4}{1.7}}{3.9}{7.0} & \cival{\gain{10.1}{3.2}}{7.1}{13.0} \\
ClinFusion-8B & \cival{\gain{17.1}{8.7}}{15.6}{18.6} & \cival{\gain{36.1}{2.6}}{35.8}{36.4} & \cival{\gain{15.1}{5.3}}{14.3}{16.0} & \cival{\gain{29.5}{12.2}}{27.5}{31.2} & \cival{\gain{13.1}{5.2}}{11.5}{14.8} & \cival{\gainnc{2.7}{0.8}}{1.8}{3.7} & \cival{\gainnc{5.3}{0.8}}{4.0}{6.8} & \cival{\gainnc{8.3}{1.4}}{6.4}{10.5} & \cival{\gainnc{6.5}{1.0}}{5.0}{8.1} & \cival{\gainnc{12.5}{2.6}}{9.7}{15.9} \\
MedARC (4B) & \cival{\gain{17.0}{11.3}}{15.7}{18.3} & \cival{\gain{36.3}{3.4}}{36.0}{36.5} & \cival{\gain{16.2}{8.3}}{15.4}{17.0} & \cival{\gain{35.4}{21.1}}{33.2}{37.3} & \cival{\gain{13.6}{6.9}}{11.9}{15.3} & \cival{\gainnc{1.0}{0.4}}{0.3}{1.9} & \cival{\gainnc{6.7}{2.7}}{1.3}{13.8} & \cival{\gainnc{0.5}{0.2}}{0.1}{0.9} & \cival{\gainnc{0.9}{0.3}}{0.2}{1.7} & \cival{\gainnc{0.9}{0.4}}{0.2}{1.9} \\
Reg2RG & \cival{\gain{18.5}{9.7}}{17.2}{19.8} & \cival{\gain{36.3}{3.3}}{36.0}{36.6} & \cival{\gain{14.3}{5.7}}{13.5}{15.2} & \cival{\gain{28.7}{10.5}}{27.2}{30.5} & \cival{\gain{10.0}{3.3}}{8.5}{11.5} & \cival{\gainnc{0.7}{\ensuremath{-}0.4}}{0.2}{1.3} & \cival{\gainnc{6.5}{0.3}}{4.1}{9.0} & \cival{\gainnc{3.1}{0.1}}{2.0}{4.3} & \cival{\gainnc{4.2}{0.2}}{2.6}{5.8} & \cival{\gainnc{4.4}{\ensuremath{-}0.1}}{2.8}{6.2} \\
AdaRAG-CT (8B) & \cival{\gain{41.2}{28.1}}{39.7}{42.5} & \cival{\gain{44.7}{14.9}}{44.1}{45.3} & \cival{\gain{43.8}{26.2}}{42.8}{45.0} & \cival{\gain{54.6}{31.4}}{53.2}{55.9} & \cival{\gain{26.1}{14.2}}{24.5}{27.8} & \cival{\gain{7.0}{3.3}}{5.7}{8.4} & \cival{\gain{18.2}{9.1}}{14.2}{22.4} & \cival{\gain{7.6}{3.6}}{5.9}{9.6} & \cival{\gain{10.7}{5.1}}{8.3}{13.3} & \cival{\gain{8.8}{4.0}}{6.6}{11.3} \\
Ker-VLJEPA-3B & \cival{\gain{40.5}{18.5}}{39.3}{41.6} & \cival{\gain{43.7}{11.7}}{43.2}{44.2} & \cival{\gain{\textbf{56.4}}{21.9}}{55.4}{57.4} & \cival{\gain{45.5}{9.5}}{44.1}{46.8} & \cival{\gain{18.6}{3.3}}{17.5}{19.7} & \cival{\gainnc{3.6}{0.6}}{2.9}{4.4} & \cival{\gain{9.7}{2.3}}{8.7}{10.9} & \cival{\gain{\textbf{35.9}}{10.7}}{32.6}{39.5} & \cival{\gain{15.3}{3.7}}{13.8}{17.0} & \cival{\gain{34.6}{9.4}}{30.2}{39.2} \\
Astra & \cival{\gain{49.4}{39.1}}{47.9}{50.8} & \cival{\gain{47.2}{18.5}}{46.6}{47.8} & \cival{\gain{41.7}{27.8}}{40.7}{42.7} & \cival{\gain{55.6}{36.0}}{54.3}{57.1} & \cival{\gain{33.8}{23.4}}{32.0}{35.4} & \cival{\gain{8.7}{6.3}}{7.5}{10.2} & \cival{\gain{17.3}{10.7}}{14.4}{20.6} & \cival{\gain{11.7}{7.0}}{9.5}{13.9} & \cival{\gain{14.0}{8.5}}{11.5}{16.3} & \cival{\gain{6.0}{3.6}}{3.8}{8.5} \\
\midrule
\multicolumn{11}{@{}l}{\textbf{Concurrent work}} \\
NV-Reason-CT & \cival{\gain{\textbf{60.0}}{51.7}}{58.5}{61.4} & \cival{\gain{\textbf{51.7}}{25.6}}{50.9}{52.4} & \cival{\gain{39.9}{28.6}}{39.0}{40.8} & \cival{\gain{\textbf{62.3}}{46.3}}{61.0}{63.6} & \cival{\gain{\textbf{34.3}}{25.9}}{32.4}{36.1} & \cival{\gain{\textbf{11.5}}{9.6}}{9.6}{13.5} & -- & \cival{\gainnc{0.0}{0.0}}{0.0}{0.0} & \cival{\gainnc{0.0}{0.0}}{0.0}{0.0} & \cival{\gainnc{0.0}{0.0}}{0.0}{0.0} \\
FORA & \cival{\gain{57.0}{47.3}}{55.6}{58.3} & \cival{\gain{50.9}{24.3}}{50.2}{51.7} & \cival{\gain{46.8}{32.8}}{45.7}{47.8} & \cival{\gain{60.1}{43.5}}{58.8}{61.5} & \cival{\gain{32.1}{23.3}}{30.5}{33.8} & \cival{\gain{9.6}{7.6}}{8.1}{11.2} & \cival{\gain{21.1}{13.6}}{18.5}{23.7} & \cival{\gain{24.5}{16.1}}{21.7}{27.5} & \cival{\gain{\textbf{22.7}}{14.8}}{20.2}{25.2} & \cival{\gain{29.2}{19.7}}{25.0}{33.4} \\
\quad meas.\ off & \cival{\gain{56.6}{46.5}}{55.2}{57.8} & \cival{\gain{50.8}{24.2}}{50.1}{51.5} & \cival{\gain{47.0}{32.7}}{46.0}{48.0} & \cival{\gain{59.9}{42.8}}{58.6}{61.1} & \cival{\gain{33.2}{24.1}}{31.5}{34.8} & \cival{\gain{10.9}{8.8}}{9.2}{12.7} & \cival{\gain{17.1}{9.5}}{14.7}{19.5} & \cival{\gain{18.6}{10.4}}{16.3}{21.1} & \cival{\gain{17.8}{9.9}}{15.5}{20.1} & \cival{\gain{23.0}{13.2}}{19.8}{26.8} \\
\midrule
\multicolumn{11}{@{}l}{\textbf{Ours: image-token route}} \\
Global (Perceiver) & \cival{\gain{42.3}{32.2}}{40.8}{43.6} & \cival{\gain{43.6}{13.6}}{43.0}{44.1} & \cival{\gain{33.2}{20.9}}{32.2}{34.2} & \cival{\gain{51.0}{33.4}}{49.4}{52.6} & \cival{\gain{24.6}{17.1}}{22.8}{26.4} & \cival{\gain{3.4}{2.4}}{2.3}{4.8} & \cival{\gain{20.4}{14.5}}{16.6}{24.5} & \cival{\gain{8.5}{5.8}}{6.8}{10.4} & \cival{\gain{12.0}{8.3}}{9.8}{14.5} & \cival{\gain{8.8}{6.3}}{6.5}{11.3} \\
Anatomy pool & \cival{\gain{43.6}{33.6}}{42.1}{45.1} & \cival{\gain{43.9}{14.1}}{43.4}{44.5} & \cival{\gain{34.5}{21.7}}{33.5}{35.6} & \cival{\gain{52.6}{35.1}}{51.0}{54.2} & \cival{\gain{29.1}{21.2}}{27.2}{30.7} & \cival{\gain{6.5}{5.1}}{4.9}{8.0} & \cival{\gain{\textbf{22.2}}{16.4}}{18.3}{26.3} & \cival{\gain{10.9}{7.8}}{8.9}{13.1} & \cival{\gain{14.6}{10.5}}{12.1}{17.2} & \cival{\gain{12.0}{9.0}}{9.2}{15.1} \\
Lesion pool & \cival{\gain{44.3}{34.3}}{42.6}{45.7} & \cival{\gain{44.5}{15.0}}{43.9}{45.2} & \cival{\gain{35.6}{23.6}}{34.6}{36.7} & \cival{\gain{52.7}{35.7}}{51.0}{54.2} & \cival{\gain{30.0}{22.5}}{28.2}{31.8} & \cival{\gain{7.6}{6.5}}{5.9}{9.5} & \cival{\gain{20.1}{13.9}}{16.1}{24.3} & \cival{\gain{9.1}{6.1}}{7.2}{11.4} & \cival{\gain{12.5}{8.4}}{10.0}{15.2} & \cival{\gain{10.4}{7.5}}{7.8}{13.0} \\
\midrule
\multicolumn{11}{@{}l}{\textbf{Ours: text route}} \\
Template & \cival{\gain{53.0}{40.6}}{51.5}{54.3} & \cival{\gain{50.0}{22.1}}{49.3}{50.7} & \cival{\gain{30.6}{14.4}}{29.9}{31.4} & \cival{\gain{25.1}{11.1}}{23.7}{26.5} & \cival{\gain{11.0}{5.4}}{9.6}{12.5} & \cival{\gainnc{0.0}{0.0}}{0.0}{0.0} & \cival{\gainnc{3.4}{0.8}}{2.6}{4.3} & \cival{\gain{10.0}{2.4}}{7.8}{12.4} & \cival{\gainnc{5.1}{1.2}}{3.9}{6.3} & \cival{\gain{15.7}{3.8}}{12.7}{19.0} \\
Prompted writer & \cival{\gain{45.7}{30.7}}{44.2}{47.0} & \cival{\gain{45.9}{15.9}}{45.2}{46.5} & \cival{\gain{37.2}{18.9}}{36.3}{38.3} & \cival{\gain{47.2}{22.6}}{45.7}{48.6} & \cival{\gain{22.8}{11.8}}{21.4}{24.3} & \cival{\gain{1.8}{1.1}}{1.0}{2.7} & \cival{\gain{3.1}{0.7}}{2.7}{3.7} & \cival{\gain{33.0}{10.1}}{29.7}{36.8} & \cival{\gain{5.7}{1.4}}{4.9}{6.7} & \cival{\gain{\textbf{51.9}}{21.3}}{47.2}{56.9} \\
Trained writer & \cival{\gain{52.4}{40.4}}{50.9}{53.7} & \cival{\gain{48.4}{20.9}}{47.7}{49.1} & \cival{\gain{38.6}{23.3}}{37.6}{39.5} & \cival{\gain{57.5}{36.7}}{56.0}{58.9} & \cival{\gain{27.5}{17.7}}{25.5}{29.4} & \cival{\gain{2.6}{1.8}}{1.5}{3.8} & \cival{\gain{17.4}{9.9}}{13.6}{21.2} & \cival{\gain{8.5}{4.6}}{6.6}{10.6} & \cival{\gain{11.4}{6.3}}{8.9}{14.0} & \cival{\gain{1.9}{1.2}}{0.8}{3.2} \\
\bottomrule
\end{tabular}}
\caption{\textbf{Findings are easier than location and size.} Results on CT-RATE ($n{=}1{,}564$ studies). Findings: macro-F1 and CRG. Location: F1 for side, lobe and segment. Size: F1 of stated sizes that belong to the correct finding and lie within 2\,mm. Numbers in parentheses give the share of headroom above each system's own permutation null; \textsuperscript{\dag} marks gains whose 95\% CI includes zero. Shaded first row: the wrong-patient report, a score that requires no information from the scan. We list BLEU-4 and ROUGE-L in Table~\ref{tab:app-overlap}; on both, the wrong-patient report outscores several published systems. FORA runs with its measurement modules on (its default) and, as in its paper, receives all reconstructions of a study; the indented row turns the modules off. The template, without LLM or training, outperforms nine of the eleven published systems on findings, yet names lobes no better than the wrong-patient report, as do six published systems. With a fine-tuned writer, only NV-Reason-CT, Astra and FORA remain ahead of the text route on more than one of findings, location and size. In the image route, pooling visual tokens by anatomical mask raises lobe F1 from 24.6 to 30.0 over a global connector. Size F1 peaks at 22.7 (FORA), against 10.0 for the wrong-patient report; without its measurement modules, FORA reaches 17.8.}
\label{tab:results-ct}\label{tab:main}
\end{table*}

\definecolor{cigrey}{gray}{0.3}
\providecommand{\cival}[3]{{\renewcommand\arraystretch{0.5}\begin{tabular}[t]{@{}c@{}}#1\\{\tiny\color{cigrey}[#2,\,#3]}\rule[-3pt]{0pt}{0pt}\end{tabular}}}
\providecommand{\nochance}{\rlap{\textsuperscript{\dag}}}
\providecommand{\hd}[1]{\begin{tabular}[b]{@{}c@{}}#1\end{tabular}}
\providecommand{\nm}[1]{\begin{tabular}[t]{@{}l@{}}#1\end{tabular}}
\providecommand{\gain}[2]{#1\,{\tiny(#2)}}
\providecommand{\gainnc}[2]{#1\textsuperscript{\dag}\,{\tiny(#2)}}
\definecolor{ctrlrow}{gray}{0.9}
\begin{table*}[t]
\centering
\scriptsize
\setlength{\tabcolsep}{3.1pt}
\setlength{\aboverulesep}{0.2ex}
\setlength{\belowrulesep}{0.3ex}
\setlength{\abovecaptionskip}{3pt}
\resizebox{\textwidth}{!}{\begin{tabular}{@{}l>{\setbox0=\hbox\bgroup}c<{\egroup}@{}cccccccccc@{}}
\toprule
 &  & \multicolumn{2}{c}{Labels} &  & \multicolumn{3}{c}{Location F1} & \multicolumn{4}{c}{Size linked to the finding} \\
\cmidrule(lr){3-4}\cmidrule(lr){6-8}\cmidrule(l){9-12}
System & FT & \multicolumn{1}{c}{Macro-F1} & \multicolumn{1}{c}{CRG} & \multicolumn{1}{c}{CTFB} & \multicolumn{1}{c}{Side} & \multicolumn{1}{c}{Lobe} & \multicolumn{1}{c}{Seg.} & \multicolumn{1}{c}{P} & \multicolumn{1}{c}{R} & \multicolumn{1}{c}{F1} & \multicolumn{1}{c}{Bin} \\
\midrule
\rowcolor{ctrlrow}\nm{Report of\\another patient} & -- & \cival{6.2}{5.8}{6.5} & \cival{36.6}{36.4}{36.8} & -- & \cival{19.9}{18.8}{21.0} & \cival{10.7}{9.8}{11.8} & \cival{1.3}{0.2}{2.5} & \cival{4.5}{3.3}{5.7} & \cival{4.5}{3.4}{5.8} & \cival{4.5}{3.4}{5.7} & \cival{4.3}{2.9}{6.0} \\
\midrule
\multicolumn{12}{@{}l}{\textbf{Published systems}} \\
CT-CHAT & -- & \cival{\gain{3.0}{1.0}}{2.8}{3.1} & \cival{\gain{36.2}{1.5}}{36.1}{36.4} & \cival{54.5}{53.9}{55.2} & \cival{\gain{22.4}{2.5}}{21.4}{23.4} & \cival{\gain{8.9}{2.1}}{7.8}{9.8} & \cival{\gainnc{0.1}{0.0}}{0.0}{0.4} & \cival{\gainnc{0.0}{\ensuremath{-}5.9}}{0.0}{0.0} & \cival{\gainnc{0.0}{\ensuremath{-}0.1}}{0.0}{0.0} & \cival{\gainnc{0.0}{\ensuremath{-}0.1}}{0.0}{0.0} & \cival{\gainnc{0.0}{0.0}}{0.0}{0.0} \\
MedGemma 1.5 4B & -- & \cival{\gain{5.8}{3.8}}{5.4}{6.3} & \cival{\gain{35.8}{2.4}}{35.6}{35.9} & \cival{54.5}{53.9}{55.2} & \cival{\gain{30.2}{15.5}}{28.8}{31.4} & \cival{\gain{14.3}{5.6}}{13.1}{15.4} & \cival{\gainnc{0.0}{0.0}}{0.0}{0.0} & \cival{\gain{3.6}{1.5}}{2.7}{4.6} & \cival{\gain{7.6}{3.3}}{5.8}{9.3} & \cival{\gain{4.9}{2.1}}{3.7}{6.1} & \cival{\gain{14.8}{7.4}}{11.9}{17.8} \\
ClinFusion-8B & -- & \cival{\gain{4.3}{1.9}}{4.0}{4.6} & \cival{\gain{35.4}{1.6}}{35.2}{35.5} & \cival{55.3}{54.6}{56.0} & \cival{\gain{24.5}{8.6}}{23.5}{25.7} & \cival{\gain{10.4}{2.3}}{9.5}{11.3} & \cival{\gainnc{0.3}{0.0}}{0.1}{0.6} & \cival{\gain{3.2}{0.7}}{2.5}{4.0} & \cival{\gain{8.8}{2.1}}{7.0}{10.5} & \cival{\gain{4.7}{1.1}}{3.7}{5.7} & \cival{\gain{14.9}{4.3}}{11.6}{17.9} \\
MedARC (4B) & -- & \cival{\gain{4.3}{2.6}}{3.9}{4.7} & \cival{\gain{35.6}{2.2}}{35.5}{35.7} & \cival{57.7}{57.0}{58.3} & \cival{\gain{32.5}{15.4}}{31.2}{33.6} & \cival{\gain{17.5}{7.2}}{16.4}{18.7} & \cival{\gainnc{2.8}{1.2}}{1.3}{4.5} & \cival{\gainnc{3.9}{0.5}}{1.6}{6.7} & \cival{\gainnc{0.6}{0.1}}{0.2}{1.1} & \cival{\gainnc{1.1}{0.1}}{0.4}{1.9} & \cival{\gainnc{1.5}{0.6}}{0.7}{2.5} \\
Reg2RG & -- & \cival{\gain{3.5}{1.0}}{3.3}{3.7} & \cival{\gain{35.5}{1.2}}{35.4}{35.7} & \cival{57.0}{56.3}{57.6} & \cival{\gain{25.5}{6.2}}{24.2}{26.7} & \cival{\gain{12.3}{3.6}}{11.1}{13.5} & \cival{\gainnc{0.3}{\ensuremath{-}0.1}}{0.0}{0.8} & \cival{\gainnc{3.2}{\ensuremath{-}0.5}}{1.9}{4.6} & \cival{\gainnc{1.8}{\ensuremath{-}0.3}}{1.1}{2.7} & \cival{\gainnc{2.3}{\ensuremath{-}0.4}}{1.4}{3.4} & \cival{\gainnc{3.6}{\ensuremath{-}0.4}}{2.3}{5.0} \\
AdaRAG-CT (8B) & -- & \cival{\gain{9.7}{5.1}}{9.2}{10.2} & \cival{\gain{41.3}{6.5}}{41.1}{41.6} & \cival{70.7}{70.1}{71.3} & \cival{\gain{35.8}{13.6}}{35.0}{36.7} & \cival{\gain{16.8}{6.1}}{15.8}{17.7} & \cival{\gain{1.8}{1.0}}{1.2}{2.4} & \cival{\gain{9.9}{4.5}}{8.0}{12.1} & \cival{\gain{7.7}{3.4}}{6.2}{9.3} & \cival{\gain{8.7}{3.9}}{7.0}{10.4} & \cival{\gain{9.1}{4.5}}{6.9}{11.5} \\
Ker-VLJEPA-3B & -- & \cival{\gain{9.2}{3.3}}{8.8}{9.5} & \cival{\gain{42.7}{5.8}}{42.4}{43.0} & \cival{\textbf{75.5}}{74.9}{76.1} & \cival{\gain{29.9}{6.0}}{29.2}{30.7} & \cival{\gain{14.4}{1.5}}{13.6}{15.1} & \cival{\gainnc{1.1}{0.3}}{0.7}{1.5} & \cival{\gain{6.1}{1.4}}{5.5}{6.8} & \cival{\gain{\textbf{26.0}}{7.0}}{23.5}{28.5} & \cival{\gain{9.9}{2.3}}{8.9}{10.9} & \cival{\gain{\textbf{26.5}}{9.0}}{23.3}{30.1} \\
Astra & -- & \cival{\gain{13.6}{10.0}}{12.8}{14.3} & \cival{\gain{40.7}{7.8}}{40.4}{41.0} & \cival{67.8}{67.2}{68.4} & \cival{\gain{37.8}{19.5}}{36.7}{39.0} & \cival{\gain{22.7}{12.4}}{21.6}{23.9} & \cival{\gain{\textbf{3.2}}{1.8}}{2.2}{4.1} & \cival{\gain{10.1}{6.0}}{8.3}{12.2} & \cival{\gain{12.3}{7.4}}{10.4}{14.3} & \cival{\gain{11.1}{6.6}}{9.2}{13.0} & \cival{\gain{20.8}{15.1}}{17.7}{23.7} \\
\midrule
\multicolumn{12}{@{}l}{\textbf{Concurrent work}} \\
NV-Reason-CT & -- & \cival{\gain{16.8}{13.0}}{16.1}{17.5} & \cival{\gain{43.4}{10.8}}{43.1}{43.7} & \cival{67.1}{66.5}{67.7} & \cival{\gain{41.6}{23.8}}{40.5}{42.7} & \cival{\gain{24.0}{14.2}}{22.8}{25.2} & \cival{\gain{2.5}{1.6}}{1.5}{3.6} & -- & \cival{\gainnc{0.0}{0.0}}{0.0}{0.0} & \cival{\gainnc{0.0}{0.0}}{0.0}{0.0} & \cival{\gainnc{0.0}{0.0}}{0.0}{0.0} \\
FORA & -- & \cival{\gain{\textbf{20.1}}{16.1}}{19.2}{20.8} & \cival{\gain{\textbf{44.6}}{12.2}}{44.3}{45.0} & \cival{69.0}{68.3}{69.7} & \cival{\gain{\textbf{43.1}}{26.6}}{41.9}{44.2} & \cival{\gain{\textbf{26.2}}{16.3}}{25.0}{27.4} & \cival{\gain{2.7}{1.5}}{2.0}{3.6} & \cival{\gain{\textbf{14.1}}{9.6}}{12.4}{15.6} & \cival{\gain{20.9}{14.6}}{18.7}{23.2} & \cival{\gain{\textbf{16.8}}{11.6}}{15.0}{18.5} & \cival{\gain{20.8}{15.9}}{17.9}{23.7} \\
\quad meas.\ off & -- & \cival{\gain{20.4}{16.4}}{19.5}{21.1} & \cival{\gain{44.8}{12.4}}{44.5}{45.1} & \cival{68.8}{68.2}{69.5} & \cival{\gain{42.7}{26.5}}{41.6}{43.8} & \cival{\gain{25.4}{15.7}}{24.3}{26.5} & \cival{\gain{3.5}{2.3}}{2.5}{4.5} & \cival{\gain{12.1}{7.3}}{10.4}{13.6} & \cival{\gain{15.2}{9.4}}{13.2}{17.2} & \cival{\gain{13.5}{8.2}}{11.7}{15.1} & \cival{\gain{14.1}{9.5}}{11.5}{16.6} \\
\midrule
\multicolumn{12}{@{}l}{\textbf{Ours: image-token route}} \\
Global (Perceiver) & no & \cival{\gain{12.3}{8.6}}{11.7}{12.9} & \cival{\gain{40.9}{7.5}}{40.7}{41.2} & \cival{66.2}{65.6}{66.9} & \cival{\gain{36.9}{19.4}}{35.9}{38.0} & \cival{\gain{21.5}{12.3}}{20.4}{22.9} & \cival{\gainnc{1.3}{0.7}}{0.6}{2.2} & \cival{\gain{13.1}{9.1}}{11.1}{15.3} & \cival{\gain{12.1}{8.4}}{10.3}{14.1} & \cival{\gain{12.6}{8.7}}{10.7}{14.5} & \cival{\gain{16.4}{12.8}}{13.7}{19.5} \\
Anatomy pool & no & \cival{\gain{11.9}{8.1}}{11.3}{12.3} & \cival{\gain{41.0}{7.6}}{40.7}{41.2} & \cival{66.8}{66.2}{67.5} & \cival{\gain{39.0}{21.9}}{37.9}{40.1} & \cival{\gain{23.4}{14.1}}{22.2}{24.6} & \cival{\gain{1.7}{1.0}}{0.9}{2.7} & \cival{\gain{12.7}{8.8}}{10.8}{14.7} & \cival{\gain{12.2}{8.4}}{10.5}{14.0} & \cival{\gain{12.4}{8.6}}{10.8}{14.1} & \cival{\gain{18.7}{15.1}}{15.8}{21.8} \\
Lesion pool & no & \cival{\gain{12.8}{8.9}}{12.1}{13.4} & \cival{\gain{41.6}{8.4}}{41.4}{41.9} & \cival{67.2}{66.6}{67.8} & \cival{\gain{39.1}{22.2}}{38.1}{40.2} & \cival{\gain{25.0}{15.5}}{23.8}{26.2} & \cival{\gainnc{1.2}{0.6}}{0.6}{1.9} & \cival{\gain{13.0}{9.0}}{11.1}{15.0} & \cival{\gain{12.3}{8.5}}{10.5}{14.1} & \cival{\gain{12.7}{8.7}}{10.9}{14.5} & \cival{\gain{19.8}{16.3}}{16.5}{23.0} \\
\midrule
\multicolumn{12}{@{}l}{\textbf{Ours: text route}} \\
Template & -- & \cival{\gain{6.4}{3.1}}{6.2}{6.6} & \cival{\gain{39.7}{5.8}}{39.5}{40.0} & \cival{63.1}{62.4}{63.9} & \cival{\gain{29.9}{16.7}}{28.5}{31.2} & \cival{\gain{9.7}{3.3}}{8.5}{10.9} & \cival{\gainnc{0.0}{0.0}}{0.0}{0.0} & \cival{\gainnc{2.0}{0.3}}{1.5}{2.5} & \cival{\gainnc{8.2}{1.5}}{6.4}{10.2} & \cival{\gainnc{3.2}{0.6}}{2.4}{3.9} & \cival{\gain{22.1}{4.7}}{19.0}{25.6} \\
Prompted writer & no & \cival{\gain{6.1}{2.2}}{5.8}{6.4} & \cival{\gain{37.4}{3.2}}{37.2}{37.6} & \cival{66.1}{65.3}{66.7} & \cival{\gain{19.7}{5.1}}{18.5}{20.8} & \cival{\gain{7.7}{2.7}}{6.8}{8.7} & \cival{\gainnc{0.0}{\ensuremath{-}0.1}}{0.0}{0.0} & \cival{\gain{3.8}{1.1}}{3.0}{4.6} & \cival{\gain{11.4}{3.4}}{9.4}{13.5} & \cival{\gain{5.7}{1.6}}{4.6}{6.9} & \cival{\gain{23.7}{8.4}}{20.3}{27.1} \\
Trained writer & no & \cival{\gain{8.2}{4.5}}{7.9}{8.5} & \cival{\gain{41.7}{8.3}}{41.4}{42.0} & \cival{66.8}{66.1}{67.4} & \cival{\gain{36.4}{18.2}}{35.2}{37.4} & \cival{\gain{19.0}{9.2}}{17.8}{20.2} & \cival{\gainnc{1.4}{0.8}}{0.4}{2.4} & \cival{\gain{11.0}{5.3}}{9.3}{12.7} & \cival{\gain{10.7}{5.1}}{9.1}{12.5} & \cival{\gain{10.9}{5.2}}{9.2}{12.5} & \cival{\gain{3.6}{2.9}}{2.2}{5.0} \\
\bottomrule
\end{tabular}}
\caption{\textbf{Published-system gaps persist at another site and in German, whereas fixed-label probes do not transfer across schemas.} Results on the in-house cohort ($n{=}2{,}953$ studies, German reports), with columns, parenthetical gains above each system's permutation null, and \textsuperscript{\dag} markers (95\% CI includes zero) as in Table~\ref{tab:main}. Findings are scored on 87 labels and are not comparable across the two tables. Shaded first row: the wrong-patient report. Published systems are applied as released (RadAgent could not be scored here), and our models run as trained on CT-RATE without local fine-tuning. Because the text-route probes are fitted solely on the 18-label CT-RATE development split, the template drops to near-chance findings (6.4 vs.\ 6.2) and names lobes no better than the wrong-patient report (9.7 vs.\ 10.7). FORA runs with its measurement modules on (its default); the indented row turns them off. Without any in-house fine-tuning, the image route holds up far better than the text route across sites and label vocabularies, and mask pooling trails only the concurrent FORA on lobe and size F1. Size remains unsolved: the best size F1 is 16.8 (FORA), against 4.5 for the wrong-patient report.}
\label{tab:results-ih}
\end{table*}

\paragraph{Extractor check.} We compared the rule-based location and size extractor with Gemma-4-31B-it, the same language model that runs RadMatch. Gemma reads each report clause and lists its lung findings with their side, lobe, segment and size. Gemma is an open-weight model that runs on our own servers, and only such self-hosted open-weight models read in-house reports. To test Gemma's reading, we drew a blind sample of clauses: 567 English clauses from CT-RATE reference and generated reports, and 300 German clauses from in-house reference reports. A second self-hosted open-weight model, Qwen3.6-27B, agrees with Gemma in both languages (F1 89--97 for side, lobe and size). On English clauses, the rule-based extractor agrees closely with Gemma (F1 84--95; Table~\ref{tab:app-extractor}). On German clauses, its precision stays high (88 for side), but it finds only 63\% of the side mentions that Gemma finds. We then let Gemma re-extract all test reports and rescored every system. In-house, side F1 rises for every system, by 4.5 points for the wrong-patient report and by 7.3 for the trained writer, so our in-house location scores are conservative. System rankings agree, and the counts of published systems against both reference points change by at most two systems. Two results depend on the extractor. First, German reports rarely state segments, and Gemma and Qwen3.6-27B agree only moderately on them (F1 52), so in-house segment F1 is unreliable with either extractor. Second, among our own variants, 10 of 40 comparisons with the trained writer move between below, level and above. The only change that touches a claim in the main text is size on CT-RATE: Gemma lowers the trained writer's size F1 from 11.4 to 8.0, so both mask-pooled connectors score higher than the writer on size.

\begin{table}[t]
\centering
\scriptsize
\setlength{\tabcolsep}{3pt}
\caption{\textbf{The rule-based extractor against a language-model reader.} \emph{Audit}: F1 of the rule-based extractor against Gemma-4-31B-it on a blind sample of report clauses (567 English CT-RATE clauses, 300 German clauses from in-house reference reports). All other columns rescore all test reports after Gemma re-extracts them, and each cell gives the rule-based reading, then Gemma's. $\rho$: Spearman correlation over the scores of all systems. \emph{Not above WPR}: published systems whose 95\% CI does not lie above the wrong-patient report. \emph{Vs.\ writer}: published systems below, level with and above the trained writer (paired 95\% CI). NV-Reason-CT states no sizes and is left out of the size counts.}
\label{tab:app-extractor}
\resizebox{\linewidth}{!}{\begin{tabular}{@{}lcccccc@{}}
\toprule
 & Audit F1 & $\rho$ & Wrong-patient report & Trained writer & Not above WPR & Vs.\ writer \\
\midrule
\multicolumn{7}{@{}l}{\textit{CT-RATE, English (11 published systems)}}\\
Side    & 94.7 & 0.99 & 30.8$\to$31.3 & 57.5$\to$58.9 & 3$\to$3 & 9/0/2$\to$9/0/2 \\
Lobe    & 90.2 & 0.97 & 12.6$\to$11.7 & 27.5$\to$24.8 & 6$\to$6 & 7/1/3$\to$7/1/3 \\
Segment & 84.4 & 0.98 & \phantom{0}1.9$\to$\phantom{0}1.7 & \phantom{0}2.6$\to$\phantom{0}3.3 & 6$\to$5 & 3/4/4$\to$3/4/4 \\
Size    & 86.2 & 0.98 & 10.0$\to$\phantom{0}8.7 & 11.4$\to$\phantom{0}8.0 & 7$\to$7 & 6/1/3$\to$4/3/3 \\
\midrule
\multicolumn{7}{@{}l}{\textit{In-house, German (10 published systems)}}\\
Side    & 73.7 & 0.95 & 19.9$\to$24.4 & 36.4$\to$43.7 & 0$\to$0 & 6/1/3$\to$7/0/3 \\
Lobe    & 75.4 & 0.96 & 10.7$\to$\phantom{0}8.9 & 19.0$\to$18.8 & 2$\to$1 & 7/0/3$\to$7/0/3 \\
Segment & 29.8 & 0.65 & \phantom{0}1.3$\to$\phantom{0}0.8 & \phantom{0}1.4$\to$\phantom{0}1.3 & 6$\to$6 & 3/5/2$\to$1/6/3 \\
Size    & 74.8 & 0.99 & \phantom{0}4.5$\to$\phantom{0}5.1 & 10.9$\to$10.3 & 5$\to$6 & 6/2/1$\to$6/2/1 \\
\bottomrule
\end{tabular}}
\end{table}

\definecolor{cigrey}{gray}{0.3}
\providecommand{\cival}[3]{{\renewcommand\arraystretch{0.5}\begin{tabular}[t]{@{}c@{}}#1\\{\tiny\color{cigrey}[#2,\,#3]}\rule[-3pt]{0pt}{0pt}\end{tabular}}}
\providecommand{\nochance}{\rlap{\textsuperscript{\dag}}}
\providecommand{\hd}[1]{\begin{tabular}[b]{@{}c@{}}#1\end{tabular}}
\providecommand{\nm}[1]{\begin{tabular}[t]{@{}l@{}}#1\end{tabular}}
\providecommand{\gain}[2]{#1\,{\tiny(#2)}}
\providecommand{\gainnc}[2]{#1\textsuperscript{\dag}\,{\tiny(#2)}}
\begin{table*}[t]
\centering
\scriptsize
\setlength{\tabcolsep}{2pt}
\renewcommand{\arraystretch}{0.9}
\setlength{\aboverulesep}{0.2ex}
\setlength{\belowrulesep}{0.3ex}
\setlength{\abovecaptionskip}{3pt}
\resizebox{\textwidth}{!}{\begin{tabular}{@{}lccccccccc@{}}
\toprule
Score & \hd{Side\\flip} & \hd{Lobe\\move} & \hd{Size\\+2\,mm} & \hd{Size\\+5\,mm} & \hd{Size\\+10\,mm} & \hd{Size\\deleted} & \hd{Size\\inserted} & \hd{Finding\\deleted} & \hd{Sentence\\swap} \\
\textit{Reports edited} & 235 & 254 & 300 & 300 & 300 & 300 & 186 & 300 & 300 \\
\midrule
Label micro-F1 & \cival{0.0\nochance}{0.0}{0.0} & \cival{0.0\nochance}{0.0}{0.0} & \cival{\ensuremath{-}0.1\nochance}{\ensuremath{-}0.2}{0.0} & \cival{\ensuremath{-}0.1\nochance}{\ensuremath{-}0.2}{0.0} & \cival{0.0\nochance}{0.0}{0.0} & \cival{\ensuremath{-}0.5}{\ensuremath{-}0.8}{\ensuremath{-}0.3} & \cival{\ensuremath{-}0.5}{\ensuremath{-}0.8}{\ensuremath{-}0.2} & \cival{\ensuremath{-}11.7}{\ensuremath{-}13.1}{\ensuremath{-}10.4} & \cival{\ensuremath{-}0.8}{\ensuremath{-}1.1}{\ensuremath{-}0.5} \\
Label macro-F1 & \cival{0.0\nochance}{0.0}{0.0} & \cival{0.0\nochance}{0.0}{0.0} & \cival{\ensuremath{-}0.1\nochance}{\ensuremath{-}0.4}{0.0} & \cival{\ensuremath{-}0.2\nochance}{\ensuremath{-}0.4}{0.0} & \cival{0.0\nochance}{0.0}{0.0} & \cival{\ensuremath{-}0.5}{\ensuremath{-}0.7}{\ensuremath{-}0.2} & \cival{\ensuremath{-}0.3}{\ensuremath{-}0.5}{\ensuremath{-}0.1} & \cival{\ensuremath{-}11.3}{\ensuremath{-}13.0}{\ensuremath{-}9.9} & \cival{\ensuremath{-}1.0}{\ensuremath{-}1.5}{\ensuremath{-}0.6} \\
CRG $\times$100 & \cival{0.0\nochance}{0.0}{0.0} & \cival{0.0\nochance}{0.0}{0.0} & \cival{\ensuremath{-}0.2\nochance}{\ensuremath{-}0.5}{0.0} & \cival{\ensuremath{-}0.2\nochance}{\ensuremath{-}0.6}{0.0} & \cival{0.0\nochance}{0.0}{0.0} & \cival{\ensuremath{-}1.3}{\ensuremath{-}2.1}{\ensuremath{-}0.7} & \cival{\ensuremath{-}1.1}{\ensuremath{-}1.8}{\ensuremath{-}0.5} & \cival{\ensuremath{-}28.8}{\ensuremath{-}30.9}{\ensuremath{-}26.7} & \cival{\ensuremath{-}2.3}{\ensuremath{-}3.2}{\ensuremath{-}1.4} \\
BLEU-4 & \cival{\ensuremath{-}1.1}{\ensuremath{-}1.2}{\ensuremath{-}1.1} & \cival{\ensuremath{-}1.1}{\ensuremath{-}1.2}{\ensuremath{-}1.1} & \cival{\ensuremath{-}1.2}{\ensuremath{-}1.2}{\ensuremath{-}1.1} & \cival{\ensuremath{-}1.2}{\ensuremath{-}1.2}{\ensuremath{-}1.1} & \cival{\ensuremath{-}1.2}{\ensuremath{-}1.2}{\ensuremath{-}1.1} & \cival{\ensuremath{-}2.3}{\ensuremath{-}2.4}{\ensuremath{-}2.1} & \cival{\ensuremath{-}2.0}{\ensuremath{-}2.1}{\ensuremath{-}1.9} & \cival{\ensuremath{-}10.3}{\ensuremath{-}11.1}{\ensuremath{-}9.5} & \cival{\ensuremath{-}2.4}{\ensuremath{-}2.5}{\ensuremath{-}2.3} \\
ROUGE-L & \cival{\ensuremath{-}0.4}{\ensuremath{-}0.5}{\ensuremath{-}0.4} & \cival{\ensuremath{-}0.5}{\ensuremath{-}0.5}{\ensuremath{-}0.4} & \cival{\ensuremath{-}0.4}{\ensuremath{-}0.5}{\ensuremath{-}0.4} & \cival{\ensuremath{-}0.5}{\ensuremath{-}0.5}{\ensuremath{-}0.4} & \cival{\ensuremath{-}0.5}{\ensuremath{-}0.5}{\ensuremath{-}0.4} & \cival{\ensuremath{-}0.8}{\ensuremath{-}0.8}{\ensuremath{-}0.7} & \cival{\ensuremath{-}0.7}{\ensuremath{-}0.7}{\ensuremath{-}0.6} & \cival{\ensuremath{-}4.8}{\ensuremath{-}5.2}{\ensuremath{-}4.5} & \cival{\ensuremath{-}9.8}{\ensuremath{-}10.3}{\ensuremath{-}9.2} \\
F1-RadGraph, simple & \cival{\ensuremath{-}1.5}{\ensuremath{-}1.7}{\ensuremath{-}1.3} & \cival{\ensuremath{-}1.7}{\ensuremath{-}1.9}{\ensuremath{-}1.5} & \cival{\ensuremath{-}2.6}{\ensuremath{-}2.9}{\ensuremath{-}2.3} & \cival{\ensuremath{-}2.5}{\ensuremath{-}2.9}{\ensuremath{-}2.2} & \cival{\ensuremath{-}1.9}{\ensuremath{-}2.1}{\ensuremath{-}1.8} & \cival{\ensuremath{-}8.2}{\ensuremath{-}8.7}{\ensuremath{-}7.7} & \cival{\ensuremath{-}7.5}{\ensuremath{-}8.1}{\ensuremath{-}7.1} & \cival{\ensuremath{-}14.5}{\ensuremath{-}15.2}{\ensuremath{-}13.8} & \cival{\ensuremath{-}8.6}{\ensuremath{-}9.2}{\ensuremath{-}8.0} \\
F1-RadGraph, partial & \cival{\ensuremath{-}2.3}{\ensuremath{-}2.6}{\ensuremath{-}2.1} & \cival{\ensuremath{-}2.5}{\ensuremath{-}2.8}{\ensuremath{-}2.3} & \cival{\ensuremath{-}3.6}{\ensuremath{-}4.1}{\ensuremath{-}3.1} & \cival{\ensuremath{-}3.4}{\ensuremath{-}3.9}{\ensuremath{-}3.0} & \cival{\ensuremath{-}2.4}{\ensuremath{-}2.6}{\ensuremath{-}2.1} & \cival{\ensuremath{-}13.9}{\ensuremath{-}14.7}{\ensuremath{-}13.2} & \cival{\ensuremath{-}12.9}{\ensuremath{-}13.7}{\ensuremath{-}12.2} & \cival{\ensuremath{-}21.1}{\ensuremath{-}22.0}{\ensuremath{-}20.2} & \cival{\ensuremath{-}14.5}{\ensuremath{-}15.4}{\ensuremath{-}13.6} \\
F1-RadGraph, complete & \cival{\ensuremath{-}2.8}{\ensuremath{-}3.1}{\ensuremath{-}2.4} & \cival{\ensuremath{-}2.9}{\ensuremath{-}3.3}{\ensuremath{-}2.6} & \cival{\ensuremath{-}3.6}{\ensuremath{-}4.2}{\ensuremath{-}3.1} & \cival{\ensuremath{-}3.4}{\ensuremath{-}4.0}{\ensuremath{-}2.9} & \cival{\ensuremath{-}2.3}{\ensuremath{-}2.6}{\ensuremath{-}2.1} & \cival{\ensuremath{-}15.4}{\ensuremath{-}16.3}{\ensuremath{-}14.6} & \cival{\ensuremath{-}14.4}{\ensuremath{-}15.2}{\ensuremath{-}13.6} & \cival{\ensuremath{-}23.6}{\ensuremath{-}24.6}{\ensuremath{-}22.5} & \cival{\ensuremath{-}16.7}{\ensuremath{-}17.8}{\ensuremath{-}15.7} \\
Side F1 & \cival{\ensuremath{-}15.0}{\ensuremath{-}17.1}{\ensuremath{-}13.1} & \cival{0.0\nochance}{0.0}{0.0} & \cival{0.0\nochance}{0.0}{0.0} & \cival{0.0\nochance}{0.0}{0.0} & \cival{0.0\nochance}{0.0}{0.0} & \cival{0.0\nochance}{0.0}{0.0} & \cival{\ensuremath{-}2.8}{\ensuremath{-}4.0}{\ensuremath{-}1.7} & \cival{\ensuremath{-}9.7}{\ensuremath{-}11.6}{\ensuremath{-}8.2} & \cival{0.0\nochance}{0.0}{0.0} \\
Lobe F1 & \cival{\ensuremath{-}23.4}{\ensuremath{-}27.1}{\ensuremath{-}20.1} & \cival{\ensuremath{-}27.9}{\ensuremath{-}30.9}{\ensuremath{-}25.4} & \cival{0.0\nochance}{0.0}{0.0} & \cival{0.0\nochance}{0.0}{0.0} & \cival{0.0\nochance}{0.0}{0.0} & \cival{0.0\nochance}{0.0}{0.0} & \cival{\ensuremath{-}2.6}{\ensuremath{-}3.8}{\ensuremath{-}1.6} & \cival{\ensuremath{-}10.8}{\ensuremath{-}13.3}{\ensuremath{-}8.8} & \cival{0.0\nochance}{0.0}{0.0} \\
Segment F1 & \cival{\ensuremath{-}37.5}{\ensuremath{-}43.0}{\ensuremath{-}31.8} & \cival{\ensuremath{-}20.1}{\ensuremath{-}25.1}{\ensuremath{-}15.3} & \cival{0.0\nochance}{0.0}{0.0} & \cival{0.0\nochance}{0.0}{0.0} & \cival{0.0\nochance}{0.0}{0.0} & \cival{0.0\nochance}{0.0}{0.0} & \cival{\ensuremath{-}2.1}{\ensuremath{-}3.7}{\ensuremath{-}0.9} & \cival{\ensuremath{-}11.3}{\ensuremath{-}15.0}{\ensuremath{-}8.1} & \cival{0.0\nochance}{0.0}{0.0} \\
Size R & \cival{\ensuremath{-}0.2\nochance}{\ensuremath{-}0.6}{0.0} & \cival{0.0\nochance}{0.0}{0.0} & \cival{\ensuremath{-}0.2\nochance}{\ensuremath{-}0.5}{0.0} & \cival{\ensuremath{-}46.1}{\ensuremath{-}50.1}{\ensuremath{-}42.3} & \cival{\ensuremath{-}46.2}{\ensuremath{-}50.2}{\ensuremath{-}42.6} & \cival{\ensuremath{-}46.7}{\ensuremath{-}50.7}{\ensuremath{-}42.9} & \cival{0.0\nochance}{0.0}{0.0} & \cival{\ensuremath{-}15.9}{\ensuremath{-}18.7}{\ensuremath{-}13.2} & \cival{0.0\nochance}{0.0}{0.0} \\
Size P & \cival{0.0\nochance}{0.0}{0.0} & \cival{0.0\nochance}{0.0}{0.0} & \cival{\ensuremath{-}0.2\nochance}{\ensuremath{-}0.5}{0.0} & \cival{\ensuremath{-}46.0}{\ensuremath{-}50.0}{\ensuremath{-}42.3} & \cival{\ensuremath{-}46.2}{\ensuremath{-}50.2}{\ensuremath{-}42.6} & \cival{\ensuremath{-}0.9\nochance}{\ensuremath{-}2.1}{0.0} & \cival{\ensuremath{-}31.3}{\ensuremath{-}33.6}{\ensuremath{-}29.1} & \cival{0.0\nochance}{0.0}{0.0} & \cival{0.0\nochance}{0.0}{0.0} \\
Size F1 & \cival{\ensuremath{-}0.1\nochance}{\ensuremath{-}0.3}{0.0} & \cival{0.0\nochance}{0.0}{0.0} & \cival{\ensuremath{-}0.2\nochance}{\ensuremath{-}0.5}{0.0} & \cival{\ensuremath{-}46.0}{\ensuremath{-}50.0}{\ensuremath{-}42.3} & \cival{\ensuremath{-}46.2}{\ensuremath{-}50.2}{\ensuremath{-}42.6} & \cival{\ensuremath{-}30.7}{\ensuremath{-}34.1}{\ensuremath{-}27.5} & \cival{\ensuremath{-}18.5}{\ensuremath{-}20.2}{\ensuremath{-}17.0} & \cival{\ensuremath{-}8.6}{\ensuremath{-}10.3}{\ensuremath{-}7.1} & \cival{0.0\nochance}{0.0}{0.0} \\
Size R, lesions only & \cival{\ensuremath{-}0.3\nochance}{\ensuremath{-}1.0}{0.0} & \cival{0.0\nochance}{0.0}{0.0} & \cival{\ensuremath{-}0.3\nochance}{\ensuremath{-}0.9}{0.0} & \cival{\ensuremath{-}53.7}{\ensuremath{-}59.5}{\ensuremath{-}48.1} & \cival{\ensuremath{-}56.0}{\ensuremath{-}61.8}{\ensuremath{-}50.4} & \cival{\ensuremath{-}54.9}{\ensuremath{-}60.4}{\ensuremath{-}49.5} & \cival{0.0\nochance}{0.0}{0.0} & \cival{\ensuremath{-}23.6}{\ensuremath{-}28.4}{\ensuremath{-}19.1} & \cival{0.0\nochance}{0.0}{0.0} \\
\bottomrule
\end{tabular}}
\caption{All injected errors (CT-RATE): mean change [95\% CI] against the unedited report. Sizes: linked to the right finding within 2\,mm, all size classes unless noted. BLEU-4 corrected for a bug that scores a perfect $n$-gram precision as 0. $^\dagger$CI includes 0.}
\label{tab:app-injected}
\end{table*}

\definecolor{cigrey}{gray}{0.3}
\providecommand{\cival}[3]{{\renewcommand\arraystretch{0.5}\begin{tabular}[t]{@{}c@{}}#1\\{\tiny\color{cigrey}[#2,\,#3]}\rule[-3pt]{0pt}{0pt}\end{tabular}}}
\providecommand{\nochance}{\rlap{\textsuperscript{\dag}}}
\providecommand{\hd}[1]{\begin{tabular}[b]{@{}c@{}}#1\end{tabular}}
\providecommand{\nm}[1]{\begin{tabular}[t]{@{}l@{}}#1\end{tabular}}
\providecommand{\gain}[2]{#1\,{\tiny(#2)}}
\providecommand{\gainnc}[2]{#1\textsuperscript{\dag}\,{\tiny(#2)}}
\definecolor{ctrlrow}{gray}{0.9}
\begin{table*}[t]
\centering
\scriptsize
\setlength{\tabcolsep}{4pt}
\setlength{\aboverulesep}{0.2ex}
\setlength{\belowrulesep}{0.3ex}
\setlength{\abovecaptionskip}{3pt}
\begin{tabular}[t]{@{}lcc@{}}
\toprule
\multicolumn{3}{@{}l}{\textbf{CT-RATE ($n{=}1{,}564$)}} \\
\midrule
System & BLEU-4 & ROUGE-L \\
\midrule
\rowcolor{ctrlrow}\nm{Report of\\another patient} & \cival{18.2}{17.5}{18.9} & \cival{32.5}{31.8}{33.2} \\
\midrule
\multicolumn{3}{@{}l}{\textbf{Published systems}} \\
CT-CHAT & \cival{24.1}{23.1}{25.2} & \cival{37.5}{36.6}{38.5} \\
RadAgent & \cival{11.3}{10.9}{11.7} & \cival{24.8}{24.4}{25.3} \\
MedGemma 1.5 4B & \cival{0.1}{0.1}{0.1} & \cival{9.7}{9.5}{9.9} \\
ClinFusion-8B & \cival{7.8}{7.2}{8.3} & \cival{20.0}{19.4}{20.6} \\
MedARC (4B) & \cival{\textbf{27.1}}{26.0}{28.2} & \cival{40.1}{39.1}{41.0} \\
Reg2RG & \cival{23.1}{22.2}{23.9} & \cival{25.1}{24.8}{25.3} \\
AdaRAG-CT (8B) & \cival{23.8}{23.0}{24.6} & \cival{36.9}{36.1}{37.6} \\
Ker-VLJEPA-3B & \cival{7.0}{6.7}{7.2} & \cival{18.3}{18.1}{18.6} \\
Astra & \cival{5.2}{5.0}{5.4} & \cival{18.4}{18.1}{18.7} \\
\midrule
\multicolumn{3}{@{}l}{\textbf{Concurrent work}} \\
NV-Reason-CT & \cival{13.0}{12.6}{13.5} & \cival{23.6}{23.3}{24.0} \\
FORA & \cival{17.7}{17.2}{18.2} & \cival{36.5}{35.9}{37.1} \\
\quad meas.\ off & \cival{17.7}{17.2}{18.2} & \cival{36.2}{35.6}{36.8} \\
\midrule
\multicolumn{3}{@{}l}{\textbf{Ours: image-token route}} \\
Global (Perceiver) & \cival{25.6}{24.6}{26.8} & \cival{40.1}{39.2}{41.2} \\
Anatomy pool & \cival{25.1}{24.1}{26.3} & \cival{39.7}{38.8}{40.8} \\
Lesion pool & \cival{25.7}{24.6}{26.9} & \cival{\textbf{40.2}}{39.2}{41.2} \\
\midrule
\multicolumn{3}{@{}l}{\textbf{Ours: text route}} \\
Template & \cival{0.0}{0.0}{0.1} & \cival{12.6}{12.5}{12.7} \\
Prompted writer & \cival{5.4}{5.1}{5.7} & \cival{17.6}{17.3}{17.9} \\
Trained writer & \cival{22.8}{21.8}{23.8} & \cival{34.6}{33.7}{35.6} \\
\bottomrule
\end{tabular}
\caption{\textbf{Surface overlap.} BLEU-4 and ROUGE-L on CT-RATE with 95\% CIs for the systems of Table~\ref{tab:main}. Shaded: the wrong-patient report. It needs no information from the scan, yet it outscores several published systems on both scores.}
\label{tab:app-overlap}
\end{table*}

\definecolor{cigrey}{gray}{0.3}
\providecommand{\cival}[3]{{\renewcommand\arraystretch{0.5}\begin{tabular}[t]{@{}c@{}}#1\\{\tiny\color{cigrey}[#2,\,#3]}\rule[-3pt]{0pt}{0pt}\end{tabular}}}
\providecommand{\nochance}{\rlap{\textsuperscript{\dag}}}
\providecommand{\hd}[1]{\begin{tabular}[b]{@{}c@{}}#1\end{tabular}}
\providecommand{\nm}[1]{\begin{tabular}[t]{@{}l@{}}#1\end{tabular}}
\providecommand{\gain}[2]{#1\,{\tiny(#2)}}
\providecommand{\gainnc}[2]{#1\textsuperscript{\dag}\,{\tiny(#2)}}
\begin{table*}[t]
\centering
\scriptsize
\setlength{\tabcolsep}{2pt}
\renewcommand{\arraystretch}{0.9}
\setlength{\aboverulesep}{0.2ex}
\setlength{\belowrulesep}{0.3ex}
\setlength{\abovecaptionskip}{3pt}
\resizebox{\textwidth}{!}{\begin{tabular}{@{}lcccccccccc@{}}
\toprule
 & \multicolumn{3}{c}{Within 2\,mm} & \multicolumn{3}{c}{Within 20\%} & \multicolumn{1}{c}{Strict} & & \multicolumn{2}{c}{Sizes stated} \\
\cmidrule(lr){2-4}\cmidrule(lr){5-7}\cmidrule(lr){8-8}\cmidrule(l){10-11}
System & \multicolumn{1}{c}{P} & \multicolumn{1}{c}{R} & \multicolumn{1}{c}{F1} & \multicolumn{1}{c}{P} & \multicolumn{1}{c}{R} & \multicolumn{1}{c}{F1} & \multicolumn{1}{c}{F1} & \multicolumn{1}{c}{\hd{MAE\\(mm)}} & \multicolumn{1}{c}{Output} & \multicolumn{1}{c}{Reference} \\
\midrule
\multicolumn{11}{@{}l}{\textbf{Published systems}} \\
CT-CHAT & \cival{\textbf{33.3}}{0.0}{100.0} & \cival{0.1}{0.0}{0.4} & \cival{0.2}{0.0}{0.7} & \cival{\textbf{33.3}}{0.0}{100.0} & \cival{0.1}{0.0}{0.4} & \cival{0.2}{0.0}{0.7} & \cival{0.2}{0.0}{0.7} & \cival{\textbf{0.0}}{0.0}{0.0} & 3 & 881 \\
RadAgent & \cival{4.1}{0.9}{8.4} & \cival{0.5}{0.1}{1.0} & \cival{0.8}{0.2}{1.7} & \cival{1.0}{0.0}{3.6} & \cival{0.1}{0.0}{0.4} & \cival{0.2}{0.0}{0.7} & \cival{0.8}{0.2}{1.7} & \cival{8.7}{4.2}{13.9} & 97 & 881 \\
MedGemma 1.5 4B & \cival{4.7}{3.4}{6.1} & \cival{6.4}{4.6}{8.3} & \cival{5.4}{3.9}{7.0} & \cival{3.4}{2.4}{4.5} & \cival{4.7}{3.2}{6.2} & \cival{4.0}{2.8}{5.2} & \cival{5.1}{3.6}{6.6} & \cival{5.2}{3.8}{6.8} & 1{,}193 & 881 \\
ClinFusion-8B & \cival{5.3}{4.0}{6.8} & \cival{8.3}{6.4}{10.5} & \cival{6.5}{5.0}{8.1} & \cival{3.7}{2.7}{4.9} & \cival{5.8}{4.0}{7.6} & \cival{4.5}{3.2}{5.9} & \cival{5.5}{4.1}{7.1} & \cival{8.6}{5.3}{12.8} & 1{,}367 & 881 \\
MedARC (4B) & \cival{6.7}{1.3}{13.8} & \cival{0.5}{0.1}{0.9} & \cival{0.9}{0.2}{1.7} & \cival{5.0}{0.0}{11.5} & \cival{0.3}{0.0}{0.8} & \cival{0.6}{0.0}{1.4} & \cival{0.9}{0.2}{1.7} & \cival{4.7}{1.9}{6.7} & 60 & 881 \\
Reg2RG & \cival{6.5}{4.1}{9.0} & \cival{3.1}{2.0}{4.3} & \cival{4.2}{2.6}{5.8} & \cival{5.1}{2.9}{7.4} & \cival{2.4}{1.4}{3.5} & \cival{3.2}{1.9}{4.7} & \cival{3.5}{2.1}{5.0} & \cival{9.0}{6.8}{12.4} & 415 & 881 \\
AdaRAG-CT (8B) & \cival{18.2}{14.2}{22.4} & \cival{7.6}{5.9}{9.6} & \cival{10.7}{8.3}{13.3} & \cival{12.2}{8.7}{15.9} & \cival{5.1}{3.6}{6.8} & \cival{7.2}{5.1}{9.4} & \cival{10.7}{8.3}{13.3} & \cival{4.3}{2.9}{6.5} & 368 & 881 \\
Ker-VLJEPA-3B & \cival{9.7}{8.7}{10.9} & \cival{\textbf{35.9}}{32.6}{39.5} & \cival{15.3}{13.8}{17.0} & \cival{7.0}{6.1}{7.9} & \cival{25.9}{23.1}{28.9} & \cival{11.0}{9.7}{12.3} & \cival{14.3}{12.7}{15.9} & \cival{4.9}{3.9}{6.2} & 3{,}251 & 881 \\
Astra & \cival{17.3}{14.4}{20.6} & \cival{11.7}{9.5}{13.9} & \cival{14.0}{11.5}{16.3} & \cival{15.3}{12.5}{18.5} & \cival{10.3}{8.4}{12.4} & \cival{12.3}{10.0}{14.6} & \cival{13.4}{11.1}{15.8} & \cival{5.1}{3.6}{6.9} & 594 & 881 \\
\midrule
\multicolumn{11}{@{}l}{\textbf{Concurrent work}} \\
NV-Reason-CT & -- & \cival{0.0}{0.0}{0.0} & \cival{0.0}{0.0}{0.0} & -- & \cival{0.0}{0.0}{0.0} & \cival{0.0}{0.0}{0.0} & \cival{0.0}{0.0}{0.0} & -- & 0 & 881 \\
FORA & \cival{21.1}{18.5}{23.7} & \cival{24.5}{21.7}{27.5} & \cival{\textbf{22.7}}{20.2}{25.2} & \cival{16.9}{14.5}{19.2} & \cival{19.6}{17.2}{22.3} & \cival{\textbf{18.2}}{15.8}{20.5} & \cival{\textbf{22.2}}{19.6}{24.6} & \cival{4.2}{3.2}{5.4} & 1{,}023 & 881 \\
\quad meas.\ off & \cival{17.1}{14.7}{19.5} & \cival{18.6}{16.3}{21.1} & \cival{17.8}{15.5}{20.1} & \cival{12.1}{10.1}{14.2} & \cival{13.2}{11.1}{15.4} & \cival{12.6}{10.6}{14.6} & \cival{17.5}{15.2}{19.8} & \cival{5.5}{4.1}{7.1} & 961 & 881 \\
\midrule
\multicolumn{11}{@{}l}{\textbf{Ours: image-token route}} \\
Global (Perceiver) & \cival{20.4}{16.6}{24.5} & \cival{8.5}{6.8}{10.4} & \cival{12.0}{9.8}{14.5} & \cival{17.4}{13.5}{21.7} & \cival{7.3}{5.6}{9.1} & \cival{10.3}{7.9}{12.8} & \cival{11.2}{8.9}{13.7} & \cival{6.2}{4.4}{8.5} & 367 & 881 \\
Anatomy pool & \cival{22.2}{18.3}{26.3} & \cival{10.9}{8.9}{13.1} & \cival{14.6}{12.1}{17.2} & \cival{21.1}{17.0}{25.1} & \cival{10.3}{8.2}{12.5} & \cival{13.9}{11.2}{16.5} & \cival{13.9}{11.4}{16.4} & \cival{5.6}{3.9}{7.6} & 432 & 881 \\
Lesion pool & \cival{20.1}{16.1}{24.3} & \cival{9.1}{7.2}{11.4} & \cival{12.5}{10.0}{15.2} & \cival{16.5}{13.0}{20.6} & \cival{7.5}{5.9}{9.3} & \cival{10.3}{8.2}{12.6} & \cival{12.0}{9.7}{14.6} & \cival{5.4}{4.0}{7.0} & 399 & 881 \\
\midrule
\multicolumn{11}{@{}l}{\textbf{Ours: text route}} \\
Template & \cival{3.4}{2.6}{4.3} & \cival{10.0}{7.8}{12.4} & \cival{5.1}{3.9}{6.3} & \cival{3.1}{2.4}{4.0} & \cival{9.2}{7.1}{11.4} & \cival{4.7}{3.6}{5.9} & \cival{4.9}{3.8}{6.1} & \cival{8.0}{6.9}{9.3} & 2{,}576 & 881 \\
Prompted writer & \cival{3.1}{2.7}{3.7} & \cival{33.0}{29.7}{36.8} & \cival{5.7}{4.9}{6.7} & \cival{2.7}{2.3}{3.2} & \cival{\textbf{28.1}}{24.9}{31.7} & \cival{4.9}{4.2}{5.7} & \cival{5.3}{4.6}{6.2} & \cival{5.4}{4.4}{6.5} & 9{,}253 & 881 \\
Trained writer & \cival{17.4}{13.6}{21.2} & \cival{8.5}{6.6}{10.6} & \cival{11.4}{8.9}{14.0} & \cival{14.9}{11.0}{18.4} & \cival{7.3}{5.3}{9.3} & \cival{9.8}{7.1}{12.2} & \cival{11.4}{8.9}{14.0} & \cival{4.4}{3.4}{5.3} & 430 & 881 \\
\midrule
\nm{Report of\\another patient} & \cival{10.0}{7.9}{12.3} & \cival{10.0}{7.8}{12.2} & \cival{10.0}{7.9}{12.1} & \cival{6.4}{4.8}{8.2} & \cival{6.4}{4.7}{8.2} & \cival{6.4}{4.8}{8.1} & \cival{9.3}{7.4}{11.3} & \cival{4.7}{3.8}{5.6} & 881 & 881 \\
\bottomrule
\end{tabular}}
\caption{Linked sizes in full, CT-RATE (nodule or mass, lymph node, opacity): pairs within 2\,mm or 20\% of the reference size; strict: 2\,mm and the same body side; MAE over all pairs. Sizes stated: counts over all reports. Bold: best.}
\label{tab:app-sizes-ct}
\end{table*}

\definecolor{cigrey}{gray}{0.3}
\providecommand{\cival}[3]{{\renewcommand\arraystretch{0.5}\begin{tabular}[t]{@{}c@{}}#1\\{\tiny\color{cigrey}[#2,\,#3]}\rule[-3pt]{0pt}{0pt}\end{tabular}}}
\providecommand{\nochance}{\rlap{\textsuperscript{\dag}}}
\providecommand{\hd}[1]{\begin{tabular}[b]{@{}c@{}}#1\end{tabular}}
\providecommand{\nm}[1]{\begin{tabular}[t]{@{}l@{}}#1\end{tabular}}
\providecommand{\gain}[2]{#1\,{\tiny(#2)}}
\providecommand{\gainnc}[2]{#1\textsuperscript{\dag}\,{\tiny(#2)}}
\begin{table*}[t]
\centering
\scriptsize
\setlength{\tabcolsep}{2pt}
\renewcommand{\arraystretch}{0.9}
\setlength{\aboverulesep}{0.2ex}
\setlength{\belowrulesep}{0.3ex}
\setlength{\abovecaptionskip}{3pt}
\resizebox{\textwidth}{!}{\begin{tabular}{@{}lcccccccccc@{}}
\toprule
 & \multicolumn{3}{c}{Within 2\,mm} & \multicolumn{3}{c}{Within 20\%} & \multicolumn{1}{c}{Strict} & & \multicolumn{2}{c}{Sizes stated} \\
\cmidrule(lr){2-4}\cmidrule(lr){5-7}\cmidrule(lr){8-8}\cmidrule(l){10-11}
System & \multicolumn{1}{c}{P} & \multicolumn{1}{c}{R} & \multicolumn{1}{c}{F1} & \multicolumn{1}{c}{P} & \multicolumn{1}{c}{R} & \multicolumn{1}{c}{F1} & \multicolumn{1}{c}{F1} & \multicolumn{1}{c}{\hd{MAE\\(mm)}} & \multicolumn{1}{c}{Output} & \multicolumn{1}{c}{Reference} \\
\midrule
\multicolumn{11}{@{}l}{\textbf{Published systems}} \\
CT-CHAT & \cival{0.0}{0.0}{0.0} & \cival{0.0}{0.0}{0.0} & \cival{0.0}{0.0}{0.0} & \cival{0.0}{0.0}{0.0} & \cival{0.0}{0.0}{0.0} & \cival{0.0}{0.0}{0.0} & \cival{0.0}{0.0}{0.0} & -- & 14 & 1{,}247 \\
MedGemma 1.5 4B & \cival{3.6}{2.7}{4.6} & \cival{7.6}{5.8}{9.3} & \cival{4.9}{3.7}{6.1} & \cival{3.3}{2.5}{4.2} & \cival{7.0}{5.4}{8.6} & \cival{4.5}{3.4}{5.6} & \cival{4.3}{3.2}{5.5} & \cival{16.5}{7.9}{30.7} & 2{,}617 & 1{,}247 \\
ClinFusion-8B & \cival{3.2}{2.5}{4.0} & \cival{8.8}{7.0}{10.5} & \cival{4.7}{3.7}{5.7} & \cival{2.4}{1.8}{3.1} & \cival{6.7}{5.1}{8.3} & \cival{3.5}{2.7}{4.5} & \cival{3.9}{3.0}{4.9} & \cival{9.8}{7.2}{12.9} & 3{,}456 & 1{,}247 \\
MedARC (4B) & \cival{3.9}{1.6}{6.7} & \cival{0.6}{0.2}{1.1} & \cival{1.1}{0.4}{1.9} & \cival{3.4}{1.4}{6.3} & \cival{0.6}{0.2}{1.0} & \cival{1.0}{0.4}{1.8} & \cival{1.0}{0.4}{1.7} & \cival{12.3}{5.7}{18.3} & 206 & 1{,}247 \\
Reg2RG & \cival{3.2}{1.9}{4.6} & \cival{1.8}{1.1}{2.7} & \cival{2.3}{1.4}{3.4} & \cival{2.4}{1.3}{3.6} & \cival{1.4}{0.7}{2.1} & \cival{1.7}{0.9}{2.6} & \cival{1.4}{0.7}{2.2} & \cival{9.2}{7.1}{11.7} & 712 & 1{,}247 \\
AdaRAG-CT (8B) & \cival{9.9}{8.0}{12.1} & \cival{7.7}{6.2}{9.3} & \cival{8.7}{7.0}{10.4} & \cival{8.0}{6.4}{9.8} & \cival{6.2}{4.9}{7.5} & \cival{7.0}{5.5}{8.5} & \cival{8.4}{6.8}{10.1} & \cival{6.3}{4.6}{8.3} & 967 & 1{,}247 \\
Ker-VLJEPA-3B & \cival{6.1}{5.5}{6.8} & \cival{\textbf{26.0}}{23.5}{28.5} & \cival{9.9}{8.9}{10.9} & \cival{4.7}{4.2}{5.3} & \cival{\textbf{20.1}}{18.1}{22.4} & \cival{7.7}{6.8}{8.6} & \cival{8.7}{7.8}{9.8} & \cival{5.9}{4.7}{7.3} & 5{,}311 & 1{,}247 \\
Astra & \cival{10.1}{8.3}{12.2} & \cival{12.3}{10.4}{14.3} & \cival{11.1}{9.2}{13.0} & \cival{8.1}{6.6}{9.9} & \cival{9.9}{8.2}{11.7} & \cival{9.0}{7.4}{10.6} & \cival{9.2}{7.5}{10.8} & \cival{7.2}{5.5}{9.1} & 1{,}522 & 1{,}247 \\
\midrule
\multicolumn{11}{@{}l}{\textbf{Concurrent work}} \\
NV-Reason-CT & -- & \cival{0.0}{0.0}{0.0} & \cival{0.0}{0.0}{0.0} & -- & \cival{0.0}{0.0}{0.0} & \cival{0.0}{0.0}{0.0} & \cival{0.0}{0.0}{0.0} & -- & 0 & 1{,}247 \\
FORA & \cival{\textbf{14.1}}{12.4}{15.6} & \cival{20.9}{18.7}{23.2} & \cival{\textbf{16.8}}{15.0}{18.5} & \cival{\textbf{12.2}}{10.7}{13.8} & \cival{18.1}{16.0}{20.2} & \cival{\textbf{14.6}}{12.9}{16.2} & \cival{\textbf{15.9}}{14.2}{17.6} & \cival{5.8}{4.3}{7.6} & 1{,}853 & 1{,}247 \\
\quad meas.\ off & \cival{12.1}{10.4}{13.6} & \cival{15.2}{13.2}{17.2} & \cival{13.5}{11.7}{15.1} & \cival{10.2}{8.7}{11.8} & \cival{12.9}{11.0}{14.7} & \cival{11.4}{9.8}{13.0} & \cival{12.3}{10.6}{13.8} & \cival{9.5}{5.0}{17.0} & 1{,}574 & 1{,}247 \\
\midrule
\multicolumn{11}{@{}l}{\textbf{Ours: image-token route}} \\
Global (Perceiver) & \cival{13.1}{11.1}{15.3} & \cival{12.1}{10.3}{14.1} & \cival{12.6}{10.7}{14.5} & \cival{11.1}{9.3}{13.1} & \cival{10.3}{8.6}{12.1} & \cival{10.7}{8.9}{12.5} & \cival{11.2}{9.5}{13.1} & \cival{8.3}{6.4}{10.6} & 1{,}153 & 1{,}247 \\
Anatomy pool & \cival{12.7}{10.8}{14.7} & \cival{12.2}{10.5}{14.0} & \cival{12.4}{10.8}{14.1} & \cival{12.1}{10.3}{13.9} & \cival{11.6}{10.0}{13.4} & \cival{11.9}{10.2}{13.5} & \cival{11.4}{9.7}{13.0} & \cival{6.8}{5.3}{8.1} & 1{,}196 & 1{,}247 \\
Lesion pool & \cival{13.0}{11.1}{15.0} & \cival{12.3}{10.5}{14.1} & \cival{12.7}{10.9}{14.5} & \cival{11.7}{9.9}{13.6} & \cival{11.1}{9.4}{12.7} & \cival{11.4}{9.7}{13.1} & \cival{11.4}{9.7}{13.1} & \cival{6.2}{4.8}{7.9} & 1{,}181 & 1{,}247 \\
\midrule
\multicolumn{11}{@{}l}{\textbf{Ours: text route}} \\
Template & \cival{2.0}{1.5}{2.5} & \cival{8.2}{6.4}{10.2} & \cival{3.2}{2.4}{3.9} & \cival{2.1}{1.7}{2.7} & \cival{9.0}{7.1}{10.8} & \cival{3.5}{2.7}{4.2} & \cival{2.5}{1.9}{3.2} & \cival{10.5}{8.6}{12.6} & 5{,}221 & 1{,}247 \\
Prompted writer & \cival{3.8}{3.0}{4.6} & \cival{11.4}{9.4}{13.5} & \cival{5.7}{4.6}{6.9} & \cival{3.1}{2.5}{3.9} & \cival{9.5}{7.7}{11.6} & \cival{4.7}{3.8}{5.8} & \cival{4.7}{3.8}{5.7} & \cival{16.1}{10.4}{25.6} & 3{,}758 & 1{,}247 \\
Trained writer & \cival{11.0}{9.3}{12.7} & \cival{10.7}{9.1}{12.5} & \cival{10.9}{9.2}{12.5} & \cival{9.9}{8.3}{11.6} & \cival{9.7}{8.1}{11.4} & \cival{9.8}{8.2}{11.4} & \cival{10.5}{8.8}{12.0} & \cival{\textbf{5.0}}{3.5}{7.1} & 1{,}220 & 1{,}247 \\
\midrule
\nm{Report of\\another patient} & \cival{4.5}{3.3}{5.7} & \cival{4.5}{3.4}{5.8} & \cival{4.5}{3.4}{5.7} & \cival{2.7}{1.8}{3.7} & \cival{2.7}{1.9}{3.7} & \cival{2.7}{1.9}{3.7} & \cival{3.3}{2.3}{4.3} & \cival{13.6}{7.0}{21.1} & 1{,}247 & 1{,}247 \\
\bottomrule
\end{tabular}}
\caption{Linked sizes in full, In-house (nodule or mass, lymph node, opacity): pairs within 2\,mm or 20\% of the reference size; strict: 2\,mm and the same body side; MAE over all pairs. Sizes stated: counts over all reports. Bold: best.}
\label{tab:app-sizes-ih}
\end{table*}

\definecolor{cigrey}{gray}{0.3}
\providecommand{\cival}[3]{{\renewcommand\arraystretch{0.5}\begin{tabular}[t]{@{}c@{}}#1\\{\tiny\color{cigrey}[#2,\,#3]}\rule[-3pt]{0pt}{0pt}\end{tabular}}}
\providecommand{\nochance}{\rlap{\textsuperscript{\dag}}}
\providecommand{\hd}[1]{\begin{tabular}[b]{@{}c@{}}#1\end{tabular}}
\providecommand{\nm}[1]{\begin{tabular}[t]{@{}l@{}}#1\end{tabular}}
\providecommand{\gain}[2]{#1\,{\tiny(#2)}}
\providecommand{\gainnc}[2]{#1\textsuperscript{\dag}\,{\tiny(#2)}}
\begin{table*}[t]
\centering
\scriptsize
\setlength{\tabcolsep}{2pt}
\renewcommand{\arraystretch}{0.9}
\setlength{\aboverulesep}{0.2ex}
\setlength{\belowrulesep}{0.3ex}
\setlength{\abovecaptionskip}{3pt}
\begin{tabular}{@{}lcccccccc@{}}
\toprule
System & \multicolumn{1}{c}{All} & \multicolumn{1}{c}{Presence} & \multicolumn{1}{c}{Location} & \multicolumn{1}{c}{Size} & \multicolumn{1}{c}{Number} & \multicolumn{1}{c}{Density} & \multicolumn{1}{c}{Morphology} & \multicolumn{1}{c}{Margin} \\
\midrule
\multicolumn{9}{@{}l}{\textbf{Published systems}} \\
CT-CHAT & \cival{15.1}{14.3}{15.8} & \cival{18.6}{17.6}{19.6} & \cival{17.7}{16.4}{19.0} & \cival{10.5}{9.0}{12.0} & \cival{21.3}{19.0}{23.5} & \cival{11.6}{9.0}{14.6} & \cival{9.8}{8.3}{11.4} & \cival{1.7}{0.2}{3.6} \\
RadAgent & \cival{27.0}{25.9}{28.1} & \cival{42.8}{41.1}{44.8} & \cival{26.1}{24.6}{27.6} & \cival{13.5}{11.9}{15.1} & \cival{34.3}{31.7}{36.8} & \cival{16.9}{13.7}{19.9} & \cival{19.2}{17.0}{21.2} & \cival{4.3}{1.9}{7.3} \\
MedGemma 1.5 4B & \cival{13.6}{12.9}{14.3} & \cival{28.7}{27.6}{29.9} & \cival{9.8}{8.9}{10.6} & \cival{8.7}{7.2}{10.5} & \cival{19.2}{17.0}{21.6} & \cival{3.2}{1.6}{5.1} & \cival{8.7}{7.2}{10.2} & \cival{0.0}{0.0}{0.0} \\
ClinFusion-8B & \cival{15.1}{14.3}{16.0} & \cival{22.6}{21.5}{23.8} & \cival{13.8}{12.7}{14.9} & \cival{13.7}{11.9}{15.4} & \cival{27.0}{24.4}{29.6} & \cival{6.8}{4.6}{9.2} & \cival{12.7}{11.1}{14.3} & \cival{13.8}{8.9}{19.5} \\
MedARC (4B) & \cival{16.2}{15.4}{17.0} & \cival{18.6}{17.6}{19.7} & \cival{13.2}{12.3}{14.2} & \cival{3.8}{2.9}{4.8} & \cival{15.6}{13.4}{17.9} & \cival{7.8}{5.2}{10.3} & \cival{25.9}{23.6}{28.2} & \cival{6.0}{2.4}{9.6} \\
Reg2RG & \cival{14.3}{13.5}{15.2} & \cival{18.1}{17.0}{19.3} & \cival{14.7}{13.5}{15.8} & \cival{8.0}{6.6}{9.5} & \cival{18.7}{16.2}{21.2} & \cival{5.8}{3.8}{8.1} & \cival{11.9}{10.2}{13.8} & \cival{0.0}{0.0}{0.0} \\
AdaRAG-CT (8B) & \cival{43.8}{42.8}{45.0} & \cival{58.0}{56.6}{59.4} & \cival{43.9}{42.5}{45.4} & \cival{17.8}{15.9}{19.7} & \cival{47.6}{44.5}{50.5} & \cival{17.8}{14.3}{21.5} & \cival{45.6}{43.2}{47.9} & \cival{14.0}{8.3}{19.6} \\
Ker-VLJEPA-3B & \cival{\textbf{56.4}}{55.4}{57.4} & \cival{\textbf{75.5}}{74.3}{76.6} & \cival{\textbf{57.7}}{56.4}{59.1} & \cival{\textbf{46.5}}{43.9}{49.3} & \cival{65.6}{63.1}{68.0} & \cival{\textbf{36.4}}{32.2}{40.7} & \cival{\textbf{48.9}}{46.6}{51.3} & \cival{20.3}{14.2}{26.3} \\
Astra & \cival{41.7}{40.7}{42.7} & \cival{54.0}{52.7}{55.3} & \cival{44.9}{43.4}{46.3} & \cival{27.7}{25.4}{30.0} & \cival{50.8}{47.7}{53.5} & \cival{26.2}{22.1}{30.5} & \cival{42.6}{40.3}{44.8} & \cival{2.9}{0.9}{5.5} \\
\midrule
\multicolumn{9}{@{}l}{\textbf{Concurrent work}} \\
NV-Reason-CT & \cival{39.9}{39.0}{40.8} & \cival{54.4}{53.0}{55.8} & \cival{46.8}{45.5}{48.3} & \cival{0.1}{0.0}{0.2} & \cival{47.6}{45.0}{50.4} & \cival{19.0}{15.2}{22.9} & \cival{41.8}{39.2}{44.0} & \cival{15.0}{9.9}{20.7} \\
FORA & \cival{46.8}{45.7}{47.8} & \cival{61.0}{59.7}{62.3} & \cival{51.7}{50.1}{53.2} & \cival{35.8}{33.4}{38.4} & \cival{59.2}{56.6}{62.0} & \cival{34.9}{30.7}{39.2} & \cival{43.3}{40.8}{45.5} & \cival{13.8}{8.1}{19.7} \\
\quad meas.\ off & \cival{47.0}{46.0}{48.0} & \cival{61.9}{60.6}{63.1} & \cival{52.2}{50.6}{53.6} & \cival{31.0}{28.6}{33.6} & \cival{56.8}{53.8}{59.6} & \cival{33.9}{29.6}{38.2} & \cival{43.4}{40.9}{45.6} & \cival{14.3}{9.3}{20.2} \\
\midrule
\multicolumn{9}{@{}l}{\textbf{Ours: image-token route}} \\
Global (Perceiver) & \cival{33.2}{32.2}{34.2} & \cival{40.3}{39.1}{41.6} & \cival{34.1}{32.7}{35.6} & \cival{18.4}{16.4}{20.5} & \cival{41.3}{38.5}{44.3} & \cival{16.4}{13.0}{19.9} & \cival{34.2}{31.8}{36.6} & \cival{18.4}{12.1}{25.1} \\
Anatomy pool & \cival{34.5}{33.5}{35.6} & \cival{40.4}{39.0}{42.0} & \cival{36.9}{35.4}{38.4} & \cival{18.2}{16.3}{20.2} & \cival{41.7}{38.8}{44.8} & \cival{17.2}{13.9}{21.0} & \cival{35.9}{33.5}{38.1} & \cival{13.5}{8.8}{18.8} \\
Lesion pool & \cival{35.6}{34.6}{36.7} & \cival{42.0}{40.6}{43.3} & \cival{38.7}{37.2}{40.1} & \cival{20.0}{18.1}{21.9} & \cival{42.0}{39.1}{44.9} & \cival{18.9}{15.3}{22.8} & \cival{37.5}{35.1}{39.9} & \cival{20.0}{13.7}{26.5} \\
\midrule
\multicolumn{9}{@{}l}{\textbf{Ours: text route}} \\
Template & \cival{30.6}{29.9}{31.4} & \cival{75.1}{73.6}{76.5} & \cival{13.4}{12.5}{14.2} & \cival{27.4}{25.0}{29.9} & \cival{\textbf{76.2}}{73.6}{78.8} & \cival{8.6}{5.9}{11.5} & \cival{26.5}{24.6}{28.2} & \cival{0.0}{0.0}{0.0} \\
Prompted writer & \cival{37.2}{36.3}{38.3} & \cival{62.1}{60.4}{63.6} & \cival{32.2}{30.9}{33.8} & \cival{32.0}{29.7}{34.4} & \cival{76.0}{73.7}{78.6} & \cival{29.0}{24.6}{33.1} & \cival{31.8}{29.7}{33.8} & \cival{\textbf{30.9}}{25.1}{37.3} \\
Trained writer & \cival{38.6}{37.6}{39.5} & \cival{48.5}{47.1}{49.7} & \cival{42.5}{41.0}{44.1} & \cival{26.6}{24.3}{28.8} & \cival{44.9}{42.2}{47.6} & \cival{8.6}{6.2}{11.2} & \cival{35.5}{33.1}{37.7} & \cival{9.7}{5.2}{14.0} \\
\bottomrule
\end{tabular}
\caption{CT-FineBench by question attribute on CT-RATE (All: every question). Bold: best.}
\label{tab:app-ctfb-ct-1}
\end{table*}

\clearpage
\begin{table*}[t]
\centering
\scriptsize
\setlength{\tabcolsep}{4pt}
\renewcommand{\arraystretch}{0.95}
\setlength{\aboverulesep}{0.2ex}
\setlength{\belowrulesep}{0.3ex}
\setlength{\abovecaptionskip}{3pt}
\begin{tabular}{@{}lcccccc@{}}
\toprule
System & \multicolumn{1}{c}{sF1 ($\uparrow$)} & \multicolumn{1}{c}{sRec ($\uparrow$)} & \multicolumn{1}{c}{sPrec ($\uparrow$)} & \multicolumn{1}{c}{sER ($\downarrow$)} & \multicolumn{1}{c}{sFN (missed)} & \multicolumn{1}{c}{sFP (unsup.)} \\
\midrule
\rowcolor{ctrlrow}Report of another patient & \cival{7.7}{6.7}{8.8} & \cival{7.8}{6.5}{9.0} & \cival{7.7}{6.6}{8.8} & \cival{3.18}{3.04}{3.34} & 1.71 & 1.47 \\
\midrule
\multicolumn{7}{@{}l}{\textbf{Published systems}} \\
CT-CHAT & \cival{12.2}{10.6}{13.7} & \cival{7.5}{6.5}{8.7} & \cival{31.3}{26.3}{36.1} & \cival{1.89}{1.76}{2.03} & 1.72 & 0.18 \\
RadAgent & \cival{11.3}{10.1}{12.5} & \cival{13.8}{12.3}{15.3} & \cival{9.6}{8.4}{10.9} & \cival{3.57}{3.39}{3.76} & 1.60 & 1.97 \\
MedGemma 1.5 4B & \cival{15.3}{13.7}{17.1} & \cival{12.0}{10.6}{13.4} & \cival{21.4}{18.9}{24.2} & \cival{2.40}{2.22}{2.58} & 1.63 & 0.76 \\
ClinFusion-8B & \cival{10.3}{8.8}{11.7} & \cival{8.0}{6.8}{9.3} & \cival{14.2}{12.0}{16.4} & \cival{2.64}{2.46}{2.84} & 1.71 & 0.94 \\
MedARC (4B) & \cival{20.5}{18.4}{22.6} & \cival{13.6}{12.1}{15.0} & \cival{42.1}{38.0}{46.4} & \cival{1.81}{1.68}{1.95} & 1.60 & 0.21 \\
Reg2RG & \cival{8.5}{7.2}{9.9} & \cival{6.9}{5.8}{8.1} & \cival{11.1}{9.2}{13.0} & \cival{2.50}{2.36}{2.65} & 1.73 & 0.77 \\
AdaRAG-CT (8B) & \cival{26.3}{24.7}{28.0} & \cival{27.1}{25.3}{28.8} & \cival{25.5}{23.8}{27.4} & \cival{2.56}{2.39}{2.74} & 1.35 & 1.21 \\
Ker-VLJEPA-3B & \cival{23.3}{22.0}{24.8} & \cival{29.0}{27.0}{30.9} & \cival{19.5}{18.2}{21.0} & \cival{3.84}{3.68}{4.02} & 1.32 & 2.52 \\
Astra & \cival{36.1}{34.1}{38.2} & \cival{30.7}{28.8}{32.6} & \cival{43.9}{41.1}{47.0} & \cival{1.80}{1.66}{1.95} & 1.29 & 0.52 \\
\midrule
\multicolumn{7}{@{}l}{\textbf{Concurrent work}} \\
NV-Reason-CT & \cival{38.9}{36.9}{41.1} & \cival{31.9}{30.0}{33.9} & \cival{49.9}{47.2}{52.8} & \cival{1.59}{1.46}{1.72} & 1.26 & 0.32 \\
FORA & \cival{40.9}{38.9}{43.0} & \cival{37.1}{35.1}{39.1} & \cival{45.6}{43.1}{48.5} & \cival{1.65}{1.51}{1.79} & 1.17 & 0.48 \\
\quad meas.\ off & \cival{41.6}{39.6}{43.6} & \cival{37.9}{35.8}{40.0} & \cival{46.1}{43.6}{48.7} & \cival{1.65}{1.51}{1.78} & 1.15 & 0.49 \\
\midrule
\multicolumn{7}{@{}l}{\textbf{Ours: image-token route}} \\
Global (Perceiver) & \cival{28.7}{26.8}{31.0} & \cival{22.8}{21.1}{24.8} & \cival{38.7}{35.8}{41.9} & \cival{1.85}{1.70}{2.01} & 1.43 & 0.42 \\
Anatomy pool & \cival{32.1}{30.1}{34.3} & \cival{25.7}{24.0}{27.6} & \cival{42.7}{39.8}{45.9} & \cival{1.78}{1.64}{1.92} & 1.38 & 0.40 \\
Lesion pool & \cival{33.6}{31.6}{35.7} & \cival{27.6}{25.9}{29.6} & \cival{42.8}{40.2}{45.7} & \cival{1.77}{1.63}{1.91} & 1.34 & 0.43 \\
\midrule
\multicolumn{7}{@{}l}{\textbf{Ours: text route}} \\
Template & \cival{18.9}{17.7}{20.3} & \cival{22.8}{21.0}{24.8} & \cival{16.2}{15.1}{17.5} & \cival{3.62}{3.43}{3.80} & 1.42 & 2.20 \\
Prompted writer & \cival{16.7}{15.3}{18.2} & \cival{23.9}{22.1}{25.7} & \cival{12.8}{11.5}{14.3} & \cival{4.63}{4.38}{4.89} & 1.40 & 3.23 \\
Trained writer & \cival{32.8}{31.1}{34.9} & \cival{28.4}{26.7}{30.4} & \cival{38.9}{36.5}{41.4} & \cival{1.81}{1.66}{1.95} & 1.32 & 0.49 \\
\bottomrule
\end{tabular}
\caption{\textbf{RadMatch clinical-significance evaluation on CT-RATE ($n{=}1{,}564$ studies).} Official RadMatch v0.3.9 metrics for clinically significant (critical, urgent, notable) findings judged by Gemma-4-31B-it at temperature zero without a study indication: significant recall (sRec, \%), significant precision (sPrec, \%), and significant errors per report (sER $=$ sFN $+$ sFP, where sFN counts missed or contradicted reference findings and sFP counts unsupported or contradicting generated findings), alongside their harmonic mean (sF1, \%). 95\% CIs from 1,000 patient-level bootstrap resamples. Shaded row: wrong-patient report. Switching FORA's measurement modules off leaves sF1, sRec, sPrec and sER virtually unchanged.}
\label{tab:app-radmatch}
\end{table*}

\begin{table*}[t]
\centering
\scriptsize
\setlength{\tabcolsep}{4pt}
\renewcommand{\arraystretch}{0.95}
\setlength{\aboverulesep}{0.2ex}
\setlength{\belowrulesep}{0.3ex}
\setlength{\abovecaptionskip}{3pt}
\begin{tabular}{@{}lccccc@{}}
\toprule
System & \hd{Abnormal called\\normal (\%)} & \hd{Wrong\\side (\%)} & \hd{Wrong\\location (\%)} & \hd{Wrong\\diagnosis (\%)} & \hd{Wrong size (\%)\\{[findings]}} \\
\midrule
\rowcolor{ctrlrow}Report of another patient & 67.0 & 21.3 & 20.6 & 32.6 & 55.6 [117] \\
\midrule
\multicolumn{6}{@{}l}{\textbf{Published systems}} \\
CT-CHAT & 79.7 & 14.2 & 13.7 & 24.0 & 61.5 [96] \\
RadAgent & 59.2 & 14.4 & 17.7 & 25.9 & 45.4 [205] \\
MedGemma 1.5 4B & 50.5 & 6.9 & 9.1 & 27.3 & 19.5 [293] \\
ClinFusion-8B & 51.6 & 9.9 & 18.5 & 29.4 & 27.4 [230] \\
MedARC (4B) & 61.4 & 12.7 & 8.3 & 25.9 & 22.3 [175] \\
Reg2RG & 80.6 & 13.3 & 12.4 & 23.8 & 40.4 [94] \\
AdaRAG-CT (8B) & 34.0 & 12.7 & 10.9 & 15.8 & 32.3 [322] \\
Ker-VLJEPA-3B & 4.1 & 13.5 & 12.4 & 21.3 & 28.6 [528] \\
Astra & 15.5 & 10.1 & 11.3 & 16.6 & 32.3 [387] \\
\midrule
\multicolumn{6}{@{}l}{\textbf{Concurrent work}} \\
NV-Reason-CT & 24.6 & 9.0 & 12.1 & 12.7 & 44.9 [405] \\
FORA & 18.7 & 8.4 & 13.1 & 12.4 & 32.2 [575] \\
\quad meas.\ off & 16.6 & 8.4 & 13.1 & 12.4 & 32.4 [565] \\
\midrule
\multicolumn{6}{@{}l}{\textbf{Ours: image-token route}} \\
Global (Perceiver) & 35.0 & 14.0 & 15.5 & 17.5 & 29.5 [329] \\
Anatomy pool & 33.1 & 11.1 & 13.2 & 16.8 & 32.1 [390] \\
Lesion pool & 31.8 & 8.8 & 12.7 & 16.3 & 32.5 [400] \\
\midrule
\multicolumn{6}{@{}l}{\textbf{Ours: text route}} \\
Template & 5.4 & 27.5 & 22.7 & 33.8 & 42.2 [663] \\
Prompted writer & 7.5 & 10.4 & 16.7 & 42.1 & 27.3 [916] \\
Trained writer & 34.7 & 11.4 & 12.6 & 12.2 & 36.2 [329] \\
\bottomrule
\end{tabular}
\caption{\textbf{RadMatch attribute-level error breakdown on CT-RATE.} First column: share of matched significant reference findings that the report called normal. Remaining columns: error rates among findings that both reports called abnormal; size errors are computed over the subset that the radiologist measured (count in brackets). Lower is better in every column. Descriptive shares without confidence intervals; denominators differ by system.}
\label{tab:app-radmatch-attr}
\end{table*}

\clearpage
\definecolor{cigrey}{gray}{0.3}
\providecommand{\cival}[3]{{\renewcommand\arraystretch{0.5}\begin{tabular}[t]{@{}c@{}}#1\\{\tiny\color{cigrey}[#2,\,#3]}\rule[-3pt]{0pt}{0pt}\end{tabular}}}
\providecommand{\nochance}{\rlap{\textsuperscript{\dag}}}
\providecommand{\hd}[1]{\begin{tabular}[b]{@{}c@{}}#1\end{tabular}}
\providecommand{\nm}[1]{\begin{tabular}[t]{@{}l@{}}#1\end{tabular}}
\providecommand{\gain}[2]{#1\,{\tiny(#2)}}
\providecommand{\gainnc}[2]{#1\textsuperscript{\dag}\,{\tiny(#2)}}
\begin{table}[t]
\centering
\scriptsize
\setlength{\tabcolsep}{4pt}
\renewcommand{\arraystretch}{0.9}
\setlength{\aboverulesep}{0.2ex}
\setlength{\belowrulesep}{0.3ex}
\setlength{\abovecaptionskip}{3pt}
\begin{tabular}{@{}lc@{}}
\toprule
Score & \multicolumn{1}{c}{Difference} \\
\midrule
\multicolumn{2}{@{}l}{\textbf{CT-RATE: Lesion pool $-$ Global (Perceiver)}} \\
Side F1 & \cival{\ensuremath{+}1.7\nochance}{\ensuremath{-}0.1}{3.3} \\
Lobe F1 & \cival{\ensuremath{+}5.4}{3.3}{7.4} \\
Segment F1 & \cival{\ensuremath{+}4.2}{2.1}{6.2} \\
Lobe F1 given detection & \cival{\ensuremath{+}8.9}{5.9}{11.8} \\
CT-FineBench & \cival{\ensuremath{+}2.4}{1.4}{3.3} \\
CT-FineBench, location & \cival{\ensuremath{+}4.6}{3.0}{6.0} \\
\midrule
\multicolumn{2}{@{}l}{\textbf{In-house: Lesion pool $-$ Global (Perceiver)}} \\
Side F1 & \cival{\ensuremath{+}2.2}{1.3}{3.2} \\
Lobe F1 & \cival{\ensuremath{+}3.4}{2.2}{4.7} \\
Segment F1 & \cival{\ensuremath{-}0.1\nochance}{\ensuremath{-}1.1}{0.8} \\
Lobe F1 given detection & \cival{\ensuremath{+}7.2}{5.1}{9.3} \\
CT-FineBench & \cival{\ensuremath{+}1.0}{0.5}{1.4} \\
CT-FineBench, location & \cival{\ensuremath{+}3.4}{2.4}{4.5} \\
\midrule
\multicolumn{2}{@{}l}{\textbf{In-house: Anatomy pool $-$ Global (Perceiver)}} \\
Side F1 & \cival{\ensuremath{+}2.1}{1.1}{3.0} \\
Lobe F1 & \cival{\ensuremath{+}1.9}{0.4}{3.1} \\
Segment F1 & \cival{\ensuremath{+}0.4\nochance}{\ensuremath{-}0.8}{1.5} \\
Lobe F1 given detection & \cival{\ensuremath{+}4.2}{1.9}{6.4} \\
CT-FineBench & \cival{\ensuremath{+}0.6}{0.2}{1.0} \\
CT-FineBench, location & \cival{\ensuremath{+}1.5}{0.5}{2.6} \\
\bottomrule
\end{tabular}
\caption{Paired differences on the studies both systems cover (95\% CI, paired bootstrap). Lobe F1 given detection is the lobe F1 over the findings that both the generated and the reference report contain, which separates location from detection. Pooling: image tokens pooled inside lesion or anatomy masks vs.\ globally. $^\dagger$CI includes 0.}
\label{tab:app-paired}
\end{table}

\clearpage

\section{Reproducibility Details and Artifacts}
\label{sec:reproducibility}

\paragraph{Scientific Artifacts and Licenses.}
We use public datasets and model weights in accordance with their intended research licenses:
\begin{itemize}
    \item \textbf{CT-RATE} \citep{hamamci2024ctrate}: Used under the Creative Commons Attribution-NonCommercial-ShareAlike 4.0 International (CC BY-NC-SA 4.0) license.
    \item \textbf{VISTA3D} \citep{he2025vista3d} and \textbf{TotalSegmentator} \citep{wasserthal2023totalsegmentator}: Open-source models used under their research licenses for segmentation.
    \item \textbf{Qwen3.5-2B} and \textbf{CoLiPRI} \citep{colipri2025}: Model weights used under their respective open research terms.
\end{itemize}

\paragraph{Compute and Infrastructure.}
All model training and linear probe evaluations were conducted on a compute cluster using 4 $\times$ NVIDIA H100 GPUs (96 GB). Training took approximately 50 GPU hours per VLM arm and 1.4 GPU hours for the LoRA writer.

\paragraph{Hyperparameters and Optimization.}
Both routes fine-tune Qwen3.5-2B with LoRA and AdamW ($\beta_1=0.9$, $\beta_2=0.999$, no weight decay), a cosine learning-rate schedule, and bf16. The text-route writer trains adapters on all linear layers for 3 epochs, with a learning rate of $10^{-4}$, 3\% warmup, and an effective batch of 16 on one GPU. The image route trains adapters on the attention projections together with the connector for 16 epochs, with an effective batch of 24 on four GPUs and learning rates of $3\times10^{-4}$ for the adapters and $10^{-3}$ for the mask-pooled connectors. The global Perceiver connector uses $5\times10^{-4}$ and a batch of 32. The released code contains the full LoRA configuration of each route.
\end{document}